%% file: main.tex
\documentclass[10pt,twocolumn,letterpaper]{article}

\usepackage[pagenumbers]{cvpr} 

\input{preamble}

\definecolor{cvprblue}{rgb}{0.21,0.49,0.74}
\usepackage[pagebackref,breaklinks,colorlinks,allcolors=cvprblue]{hyperref}

\def\confName{CVPR}
\def\confYear{2027}

\title{Rigid Positional Encoding for Multi-View Transformers}

\makeatletter
\patchcmd{\@maketitle}{\vskip .375in}{\vskip 11pt}{}{}
\patchcmd{\@maketitle}{\vspace*{24pt}}{\vspace*{12pt}}{}{}
\makeatother

\author{%
Shengbin Guo\textsuperscript{1}\quad
Xunzhi Xiang\textsuperscript{1}\quad
Zhengxuan Wei\textsuperscript{1}\quad
Xin Tan\textsuperscript{2,\textdagger}\quad
Qi Fan\textsuperscript{1,\textdagger}\\
\textsuperscript{1}\,Nanjing University\qquad
\textsuperscript{2}\,East China Normal University\qquad
\textsuperscript{\textdagger}\,Corresponding authors\\
{\small\ttfamily \{shengbinguo2022, fanqics\}@gmail.com\quad xtan@cs.ecnu.edu.cn}
}

\begin{document}
\maketitle
\input{sec/0_abstract}
\input{sec/1_intro}
\input{sec/2_related}
\input{sec/3_method}
\input{sec/4_experiment}

\input{sec/5_conclusion}

{
    \small
    \bibliographystyle{ieeenat_fullname}
    \bibliography{main}
}

\input{supp}

\end{document}

%% file: preamble.tex
\usepackage{amsmath,amssymb,amsthm}
\newtheorem{theorem}{Theorem}
\usepackage{booktabs}   
\usepackage{multirow}   
\usepackage{makecell}   
\usepackage{array}      
\usepackage{threeparttable} 
\usepackage{graphicx}
\usepackage{microtype}
\usepackage{xcolor}
\usepackage{algorithm}
\usepackage{algpseudocode}

%% file: sec/0_abstract.tex

\begin{abstract}
Multi-view tasks typically require encoding 3D relationships between image patches.
However, existing methods often define positions as image-plane coordinates or restrict geometric transforms to homogeneous matrices, limiting the expressivity of positional encoding.
We introduce Rigid Positional Encoding (RigidPE), which treats each token as a rigid body with an $\mathrm{SE}(3)$ pose and encodes feature channels using general matrix representations.
Camera geometry and patch rays determine token poses.
Independent token transforms yield exact relative geometry in attention scores and value aggregation, with invariance to the global frame and linear encoding overhead.
To enable richer geometric interactions, we characterize a class of faithful, indecomposable representations with linear translation dependence and confirm the benefits of general encodings over homogeneous matrices.
Experiments on several tasks demonstrate that RigidPE improves performance across architectures, with better runtime and memory scaling than query-view projection methods.
Our code is available at \href{https://github.com/Previsior/RigidPE}{here}.
\end{abstract}

%% file: sec/1_intro.tex
\section{Introduction}
\label{sec:intro}

Transformers~\cite{Transformer} typically use attention to model token interactions in visual recognition~\cite{ViT,DINOv2}, reconstruction~\cite{DUSt3R}, and generation~\cite{DiT}, relying on positional encoding to supply spatial structure.
For sequences and image grids, rotary positional encoding (RoPE)~\cite{RoPE,RoPEViT} captures relative positions through coordinate-dependent rotations of individual tokens, with encoding overhead linear in token count.

However, multi-view tasks require a richer concept of \textit{position}. They usually need to reason about a scene from observations taken at different locations and orientations.
Each image has its own coordinate system, while camera intrinsics determine how its pixels map to viewing directions.
Relating two patches therefore involves both their viewing rays and the relative rotation and translation of their cameras, which image coordinates alone cannot express.
This challenge arises across 3D perception and generation, including novel view synthesis, depth estimation, spatial understanding, and video generation~\cite{LVSM,RayZer,UniMatch,DA3,VGGT,CameraCtrl,ReCamMaster,GEN3C}.
The central question is: \textit{how should we define position and encode it expressively and efficiently in transformers?}

A naive approach supplies camera geometry through raymaps, attaching ray origins and directions or Pl\"ucker coordinates to image tokens~\cite{SRT,LVSM,CamCo}.
Recent relative encodings incorporate geometry directly into attention through two main routes: transforming features with camera or ray-frame matrices~\cite{GTA,PRoPE,UCPE}, and applying RoPE to ray or projected coordinates~\cite{RoRE,RayRoPE,URoPE}.
However, coordinate-based methods still define positions through image-plane or ray coordinates; matrix-based methods restrict geometric transforms to homogeneous matrices and their variants.
These choices limit attention's ability to model 3D geometry, while query-view projection methods~\cite{URoPE,RayRoPE} further increase computation and memory costs.

To ground attention in three-dimensional geometry, we propose to define token positions through local coordinate frames.
Each frame has an origin and an orientation, and transformations between frames combine translations and rotations.
These transformations form $\mathrm{SE}(3)$, the group of rigid motions, making it a natural space for encoding token positions.
We introduce \textbf{Rigid Positional Encoding (RigidPE)}, which treats every token as a rigid body with pose $g_i=(R_i,t_i)\in\mathrm{SE}(3)$.
For an image patch, the camera center provides the origin and its viewing ray determines the local viewing direction, incorporating both camera extrinsics and intrinsics.
We use general matrix representations $\rho$ of $\mathrm{SE}(3)$ to encode these poses across attention feature channels.
The representation law, $\rho(g_i)^{-1}\rho(g_j)=\rho(g_i^{-1}g_j)$, makes independently encoded token poses yield their exact relative rigid transformation.
Applied to both attention scores and value aggregation, this construction unifies geometry within and across views.
The encoded relative geometry is unchanged by a common transformation of the global reference frame, and the positional transforms require only linear additional work in the number of tokens.

To obtain expressive representations of these positions, we derive a constructive characterization of finite-dimensional real, faithful, indecomposable $\mathrm{SE}(3)$ representations whose dependence on translation is at most linear.
Faithfulness ensures that distinct rigid motions have distinct representation matrices.
Indecomposability rules out a decomposition into independent representations.
The resulting family couples rotation and translation, including the homogeneous representation and general extensions.
The general components capture richer rotational structure while remaining coupled to translation within the same representation.
Their direct sums provide positional encodings for a given feature dimension while preserving the group structure.

We evaluate RigidPE on novel view synthesis, stereo depth estimation, camera estimation, and spatial cognition across different model architectures.
RigidPE improves reconstruction and geometric prediction across datasets.
It can also reduce computational overhead relative to encodings that process each query view separately.
Ablations show further gains from general representations, supporting the practical value of the formulation.
Our contributions are:
\begin{itemize}
    \item We propose RigidPE, which assigns each token an $\mathrm{SE}(3)$ pose and uses general group representations to encode rigid positional relationships across feature channels.
    \item We derive a constructive characterization of faithful, indecomposable representations of $\mathrm{SE}(3)$ with at most linear translation dependence, enabling exact relative encoding through independent token transformations.
    \item We demonstrate the effectiveness and efficiency of RigidPE across tasks, datasets, and architectures, and validate the benefit of extending beyond the homogeneous representation.
\end{itemize}

%% file: sec/2_related.tex
\section{Related Work}
\label{sec:related}

\paragraph{Multi-view transformers.}
Multi-view vision combines observations from multiple viewpoints for 3D perception and generation, with applications in novel view synthesis, scene reconstruction, depth estimation, camera pose estimation, spatial reasoning, and video generation~\cite{NeRF,3DGS,pixelSplat,MVSplat,MASt3R,DeMoN,UniMatch,RayDiffusion,Pi3,MOCHI,ViewCrafter,CamCo,LVSM,RayZer,VGGT}.
Transformers generally address these tasks by representing image patches as tokens and exchanging information across views through attention~\cite{SRT,OSRT,RePAST,CUT3R}.

Across these tasks, comparing observations often requires accounting for their viewing directions and relative camera poses.
Whether camera geometry is provided or estimated, image-grid coordinates alone cannot express these three-dimensional relationships.
Some methods use explicit projections~\cite{DETR3D,BEVFormer} or epipolar constraints~\cite{LFNR,GPNR} to guide feature sampling and cross-view attention.
Such designs tie geometric reasoning to particular sampling procedures or attention patterns.
Standard attention permits broader feature exchange, but leaves camera geometry unspecified.
This motivates geometric positional encodings that supply spatial relationships within standard attention and can be applied across models and tasks.

\paragraph{Geometric positional encoding.}
Absolute and relative positional encodings usually introduce token structure through feature embeddings~\cite{Transformer,RelativePE}, attention biases~\cite{Swin}, or transformations such as RoPE~\cite{RoPE,STRING,LieRE}.
For geometric inputs, raymaps supply camera information as input features, while SCoPE~\cite{SCoPE} adds ray information to queries and keys.
Another line applies RoPE to geometric coordinates: the 4DoF formulation of CaPE~\cite{CaPE} encodes camera parameters, RoRE~\cite{RoRE} encodes ray coordinates with learned frequencies, RayRoPE~\cite{RayRoPE} and URoPE~\cite{URoPE} encode points along viewing rays after projection into query views.
However, these rotary methods define positions through image-plane or ray coordinates, without assigning tokens complete rigid poses.
World-coordinate raymaps also depend on the reference frame, and query-view projection repeats encoding across views.
RigidPE defines each token's position in $\mathrm{SE}(3)$ and uses group representations to obtain relative rigid transformations from independent per-token encodings.

Matrix-based methods provide a complementary route through geometric feature transformations.
The 6DoF formulation of CaPE~\cite{CaPE} and the $\mathrm{SE}(3)$ component of GTA~\cite{GTA} use camera-level homogeneous matrices, with GTA also transforming values and outputs.
PRoPE~\cite{PRoPE} incorporates intrinsics through projective matrices, and DPPE~\cite{DPPE} studies decoupling rotation and translation in this family of encodings.
UCPE~\cite{UCPE,Sana} constructs a local coordinate frame for each ray and combines its homogeneous transformation with RoPE.
But these methods use only homogeneous matrices or their variants for geometric encoding, leaving the potential of general group representations unexplored.
Camera-level transforms additionally assign the same rigid pose to every patch in an image.
To unify token geometry and extend its representation, RigidPE assigns each token an $\mathrm{SE}(3)$ pose and encodes attention feature channels through general group representations.
Within-view and cross-view relationships then follow the same rigid-motion composition law.

%% file: sec/3_method.tex
\section{Method}
\label{sec:method}

RigidPE treats each token as a rigid body and encodes its $\mathrm{SE}(3)$ pose through general matrix representations.
We first describe how group representations introduce relative positions into attention in~\cref{sec:preliminaries}, then construct token poses and their feature transformations in~\cref{sec:rigidpe}.

\subsection{Preliminaries}
\label{sec:preliminaries}

\paragraph{Attention.}
For one attention head, linear projections map each token feature $x_i$ to column vectors $q_i,k_i,v_i\in\mathbb R^{d_h}$.
We denote queries and keys after QK-Norm by $\bar q_i,\bar k_i$ and apply positional encoding after normalization.
Standard attention computes similarity weights and aggregates values:
\begin{equation}
\label{eq:attention}
\alpha_{ij}=\operatorname{softmax}_{j}\!\left(
\frac{\bar q_i^\top\bar k_j}{\sqrt{d_h}}\right),
\qquad h_i=\sum_j\alpha_{ij}v_j.
\end{equation}
Outputs from different heads are then concatenated and linearly projected.

\paragraph{Positions and group representations.}
A group $G$ describes transformations with associative composition, an identity $e$, and inverses.
A real matrix representation $\rho:G\to\mathrm{GL}(d_h,\mathbb R)$ maps them to invertible feature transformations satisfying $\rho(g_1g_2)=\rho(g_1)\rho(g_2)$ and $\rho(e)=I$.
For token positions $g_i,g_j\in G$, define $\Delta_{ij}=g_i^{-1}g_j$.
Then
\begin{equation}
\label{eq:relative_representation}
\rho(g_i)^{-1}\rho(g_j)=\rho(\Delta_{ij}).
\end{equation}
Examples include RoPE's planar rotations representing additive positions~\cite{RoPE}, homogeneous matrices representing camera poses~\cite{CaPE,GTA}, and Wigner-$D$ matrices representing three-dimensional rotations~\cite{TFN,SE3Transformer}. We present a detailed description in the appendix.

\paragraph{QK positional encoding.}
To make similarity depend on relative position, transform each query and key independently:
\begin{equation}
\label{eq:qk_pe}
\hat q_i=\rho(g_i)^{-\top}\bar q_i,
\qquad \hat k_i=\rho(g_i)\bar k_i.
\end{equation}
Their inner product becomes
\begin{equation}
\label{eq:relative_score}
\begin{aligned}
\hat q_i^\top\hat k_j
=\bar q_i^\top\rho(g_i)^{-1}\rho(g_j)\bar k_j
=\bar q_i^\top\rho(\Delta_{ij})\bar k_j,
\end{aligned}
\end{equation}
which replaces the inner product in~\cref{eq:attention} when computing $\alpha_{ij}$.
The inverse transpose on queries produces the relative transformation.
For orthogonal representations, $\rho(g)^{-\top}=\rho(g)$, recovering the same transformation on queries and keys used by RoPE~\cite{RoPE}.

\paragraph{VO positional encoding.}
Relative geometry can also act on the information being aggregated~\cite{GTA,FiX}.
Using a representation $\rho_V$, transform values and map the aggregate back to the query token's local feature coordinates:
\begin{equation}
\label{eq:vo_pe}
\begin{aligned}
\hat v_j&=\rho_V(g_j)v_j,\\
\hat h_i&=\rho_V(g_i)^{-1}\sum_j\alpha_{ij}\hat v_j
=\sum_j\alpha_{ij}\rho_V(\Delta_{ij})v_j.
\end{aligned}
\end{equation}


QK-PE determines aggregation weights, while VO-PE transforms the aggregated content.
The representations $\rho$ and $\rho_V$ may differ.
Both constructions retain standard attention between independent token transformations, with positional encoding overhead linear in token count.

\begin{figure}[t]
  \centering
  \includegraphics[width=\linewidth]{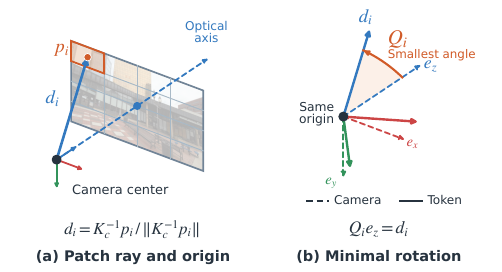}
  \caption{\textbf{Assigning an SE(3) pose to each patch token.}
  (a) The patch center $p_i$ determines a unit ray $d_i$ via $K_c$.
  The token frame shares the camera center.
  (b) The minimum-angle rotation $Q_i$ aligns the camera's optical axis $e_z$ with $d_i$ and rotates the remaining axes.
  Given the camera-to-world pose $(R_c,t_c)$, the token-to-world pose is $g_i=(R_i,t_i)=(R_cQ_i,t_c)\in\mathrm{SE}(3)$.}
  \label{fig:token_pose}
\end{figure}

\subsection{Rigid Positional Encoding}
\label{sec:rigidpe}

\paragraph{Tokens as rigid frames.}
As shown in~\cref{fig:token_pose}, we assign each token a local coordinate frame whose orientation and origin define its position $g_i=(R_i,t_i)\in\mathrm{SE}(3)$.
Using column coordinates, a camera-to-world or token-to-world transformation is
\begin{equation}
\label{eq:rigid_pose}
T=\begin{pmatrix}R&t\\0&1\end{pmatrix},
\qquad x_{\mathrm{world}}=Rx_{\mathrm{local}}+t,
\end{equation}
where $R\in\mathrm{SO}(3)$ and $t\in\mathbb R^3$.
Composition follows $(R,t)(R',t')=(RR',t+Rt')$.
For each image patch, we place the frame at the camera center and orient it using the ray passing through the patch center.

Let $c=c(i)$ denote the camera of token $i$, with intrinsics $K_c$ and pose $T_c$.
We use camera axes pointing right, down, and forward.
The patch center $p_i=(u_i,v_i,1)^\top$ defines a unit ray in camera coordinates:
$d_i=K_c^{-1}p_i/\|K_c^{-1}p_i\|$.
At the principal point, this ray coincides with the optical axis $e_z=(0,0,1)^\top$, and the token frame should coincide with the camera frame.

For other patches, the ray specifies the local $z$-axis but leaves a rotation about that axis undetermined.
We choose the \textbf{smallest rotation} aligning $e_z$ with $d_i$:
\begin{equation}
\label{eq:minimal_rotation}
Q_i=\operatorname*{arg\,min}_{Q\in\mathrm{SO}(3)}
d_{\mathrm{SO}(3)}(I,Q)
\quad\mathrm{s.t.}\quad Qe_z=d_i,
\end{equation}
where $d_{\mathrm{SO}(3)}$ is the geodesic distance measured by rotation angle.
For forward-facing pinhole rays, the solution is
\begin{equation}
\label{eq:minimal_rotation_closed}
Q_i=I+A_i+\frac{A_i^2}{1+e_z^\top d_i},
\qquad A_i=[e_z\times d_i]_\times,
\end{equation}
with $[u]_\times v=u\times v$.
The resulting token pose is
\begin{equation}
\label{eq:token_pose}
T_i=T_c\begin{pmatrix}Q_i&0\\0&1\end{pmatrix}
=\begin{pmatrix}R_cQ_i&t_c\\0&1\end{pmatrix}.
\end{equation}
At the principal point, $Q_i=I$ and $T_i=T_c$.
Thus, intrinsics determine the local viewing direction, and extrinsics place the frame in the world.

The relative pose maps token $j$'s coordinates into token $i$'s coordinates:
\begin{equation}
\label{eq:relative_pose}
\Delta_{ij}=g_i^{-1}g_j
=\left(R_i^\top R_j,\;R_i^\top(t_j-t_i)\right).
\end{equation}
Within one view, this reduces to $(Q_i^\top Q_j,0)$, distinguishing patch orientations even though their origins coincide.
Across views, the same expression includes both relative rotation and translation.
A common change of world frame leaves it unchanged:
\begin{equation}
\label{eq:global_frame_invariance}
(g_0g_i)^{-1}(g_0g_j)=g_i^{-1}g_j.
\end{equation}
Consequently, QK-PE and VO-PE encode within-view and cross-view geometry through the same relative rigid motion, independently of the world reference frame.

\paragraph{Representing rigid positions.}
With token poses defined, we now construct their action on feature channels.
Homogeneous matrices provide one four-dimensional representation; general representations extend this construction to richer feature spaces.
Any finite-dimensional real continuous representation of $\mathrm{SE}(3)$ has the form~\cite{LieGroups}:
$\rho(R,t)=\exp\!\bigl(N(t)\bigr)D(R),
\ N(t)=\sum_{k\in\{x,y,z\}}t_kN_k$,
where $D(R)=\rho(R,0)$ represents rotations and $N_k$ are translation generators.
We consider representations with at most linear translation dependence: $\rho(I,t)=I+P(t)$ for a linear map $P$ (considered for numerical stability, see~ \cref{fig:numerical_stability}(b)).
We seek faithful building blocks, which distinguish all rigid motions, and indecomposable ones, which cannot split into two nonzero invariant direct summands.

Let $D^{(\ell)}(R)$ denote the real orthogonal Wigner-$D$ representation on $V_\ell\cong\mathbb R^{2\ell+1}$~\cite{e3nn}, with $D^{(0)}(R)=1$ and $D^{(1)}(R)=R$.
The following characterization organizes features into two parts: each rotates within itself, while translation couples one into the other.

\begin{theorem}[Representations with linear translation dependence]
\label{thm:linear_se3}
Every finite-dimensional real continuous, faithful, indecomposable $\mathrm{SE}(3)$ representation with at most linear translation dependence admits, up to a fixed change of basis, the form
\begin{equation}
\label{eq:se3_block_form}
\rho_A(R,t)=
\begin{pmatrix}
D_T(R)&C(t)D_S(R)\\
0&D_S(R)
\end{pmatrix},
\end{equation}
where
\begin{equation}
\label{eq:se3_block_components}
\begin{aligned}
D_T(R)&=\bigoplus_a I_{m_a}\otimes D^{(a)}(R),\\
D_S(R)&=\bigoplus_b I_{n_b}\otimes D^{(b)}(R),\\
[C(t)]_{ab}&=A_{ab}\otimes C^{\mathrm{CG}}_{ab}(t).
\end{aligned}
\end{equation}
Here $m_a,n_b$ are nonnegative multiplicities with finite support, and $A_{ab}\in\mathbb R^{m_a\times n_b}$.
For nonnegative integers $a,b$ satisfying $|a-b|\le1$ and $a+b\ge1$, $C^{\mathrm{CG}}_{ab}(t):V_b\to V_a$ is a fixed nonzero Clebsch--Gordan coupling, linear in $t$, satisfying
\begin{equation}
\label{eq:cg_equivariance}
C^{\mathrm{CG}}_{ab}(Rt)
=D^{(a)}(R)C^{\mathrm{CG}}_{ab}(t)D^{(b)}(R)^\top.
\end{equation}
Other coupling blocks are zero.
Conversely, this construction is faithful and indecomposable exactly when some $A_{ab}\ne0$ and the collection $\{A_{ab}\}$ admits no simultaneous decomposition of its source and target multiplicity spaces into two nonzero direct summands.
\end{theorem}

The diagonal blocks specify rotation, and $C(t)$ couples translation to these rotational features. \cref{eq:cg_equivariance} ensures that rotating the translation agrees with rotating its feature action.
The appendix provides the proof, generator conditions, full equivalence criteria, and conventions for the real basis and CG coefficients, including indexing, signs, normalization, and scaling.


\begin{table*}[t]
\centering
\caption{Novel-View Synthesis results on decoder-only model.
The step time and memory usage on RealEstate10K are the same as DL3DV.
The memory usage on DL3DV is higher than Objaverse because it uses a camera estimator and does not enable checkpointing.}
\label{tab:nvs_decoder_only}
\setlength{\tabcolsep}{2.5pt}
\renewcommand{\arraystretch}{1}
\resizebox{\textwidth}{!}{%
\begin{tabular}{l|ccccc|ccc|ccccc}
\toprule
\multirow{2}{*}{Method}
& \multicolumn{5}{c|}{DL3DV}
& \multicolumn{3}{c|}{RealEstate10K}
& \multicolumn{5}{c}{Objaverse} \\
\cmidrule(lr){2-6}
\cmidrule(lr){7-9}
\cmidrule(lr){10-14}
& PSNR $\uparrow$
& SSIM $\uparrow$
& LPIPS $\downarrow$
& Time (s)
& Mem GiB
& PSNR $\uparrow$
& SSIM $\uparrow$
& LPIPS $\downarrow$
& PSNR $\uparrow$
& SSIM $\uparrow$
& LPIPS $\downarrow$
& Time (s)
& Mem GiB \\
\midrule
Pl\"ucker
& 24.74 & 0.7731 & \underline{0.1933} & \textbf{2.20} & \underline{86.5}
& 32.83 & 0.9442 & 0.0738
& 39.70 & 0.9631 & 0.0423 & \textbf{1.65} & \underline{20.8} \\
PRoPE
& \underline{25.05} & 0.7783 & 0.1993 & 2.72 & \textbf{85.5}
& \underline{33.00} & \underline{0.9455} & 0.0756
& \underline{40.36} & \underline{0.9657} & 0.0427 & 2.20 & \textbf{20.7} \\
RayRoPE
& 24.97 & 0.7753 & 0.1964 & 5.20 & 93.3
& 32.46 & 0.9396 & 0.0806
& 39.95 & 0.9631 & 0.0446 & 4.72 & 30.2 \\
URoPE
& 24.90 & 0.7742 & 0.1966 & 5.13 & 94.0
& 32.51 & 0.9398 & 0.0805
& 39.50 & 0.9615 & 0.0458 & 4.07 & 24.8 \\
SCoPE
& \underline{25.05} & \underline{0.7821} & 0.1953 & 2.56 & 91.7
& 32.96 & \underline{0.9455} & \underline{0.0736}
& 40.07 & 0.9652 & \underline{0.0401} & 2.17 & 21.0 \\
RigidPE
& \textbf{25.40} & \textbf{0.7948} & \textbf{0.1794} & \underline{2.51} & 90.7
& \textbf{33.36} & \textbf{0.9496} & \textbf{0.0694}
& \textbf{40.50} & \textbf{0.9670} & \textbf{0.0399} & \underline{1.92} & 22.5 \\
\bottomrule
\end{tabular}%
}
\end{table*}

\begin{table}[t]
\centering
\caption{Novel-View Synthesis results on encoder-decoder model.}
\label{tab:nvs_encoder_decoder}
\setlength{\tabcolsep}{3pt}
\renewcommand{\arraystretch}{1}
\resizebox{\columnwidth}{!}{%
\begin{tabular}{l|ccc|ccc}
\toprule
\multirow{2}{*}{Method}
& \multicolumn{3}{c|}{DL3DV}
& \multicolumn{3}{c}{Objaverse} \\
\cmidrule(lr){2-4}
\cmidrule(lr){5-7}
& PSNR $\uparrow$
& SSIM $\uparrow$
& LPIPS $\downarrow$
& PSNR $\uparrow$
& SSIM $\uparrow$
& LPIPS $\downarrow$ \\
\midrule
Pl\"ucker
& 21.56 & 0.6103 & 0.3047
& 32.56 & 0.9167 & 0.0947 \\
Sinusoidal
& \underline{22.33} & \underline{0.6573} & \underline{0.2963}
& \underline{37.13} & \underline{0.9454} & \underline{0.0697} \\
2D RoPE
& 21.02 & 0.5900 & 0.3366
& 33.49 & 0.9333 & 0.0800 \\
RigidPE
& \textbf{22.91} & \textbf{0.6844} & \textbf{0.2544}
& \textbf{37.67} & \textbf{0.9465} & \textbf{0.0572} \\
\bottomrule
\end{tabular}%
}
\end{table}

\paragraph{A family of representation blocks.}
We instantiate the theorem with one rotation block on each side and a fixed nonzero coupling:
\begin{equation}
\label{eq:rho_ab}
\rho_{ab}(R,t)=
\begin{pmatrix}
D^{(a)}(R)&C_{ab}(t)D^{(b)}(R)\\
0&D^{(b)}(R)
\end{pmatrix}.
\end{equation}
Features are ordered as $(x_a,x_b)\in V_a\oplus V_b$, with translation coupling $V_b$ into $V_a$.
Each allowed pair $(a,b)$ gives a faithful, indecomposable representation of dimension $d_{ab}=2(a+b+1)$.
Increasing these orders introduces richer rotational structure coupled to translation, whose dependence remains linear.

The simplest examples recover familiar geometric transformations.
With $C_{10}(t)=t$, we obtain the homogeneous representation $\rho_{10}(R,t)=T$ acting on point coordinates.
Choosing $C_{11}(t)=[t]_\times$ and $C_{01}(t)=t^\top$ gives
\begin{equation}
\label{eq:low_order_examples}
\begin{aligned}
\rho_{11}(R,t)=\begin{pmatrix}R&[t]_\times R\\0&R\end{pmatrix},
\rho_{01}(R,t)=\begin{pmatrix}1&t^\top R\\0&R\end{pmatrix}.
\end{aligned}
\end{equation}
The former is the adjoint representation with linear velocity preceding angular velocity; the latter transforms plane parameters $(s,n)$ defined by $n^\top x=s$.
These examples and higher-order blocks share the same construction.

Finally, direct sums fill the attention head dimension:
\begin{equation}
\label{eq:representation_direct_sum}
\begin{aligned}
\rho(g)=\bigoplus_{(a,b)}\rho_{ab}(g)^{\oplus k_{ab}},
\sum_{a,b}2(a+b+1)k_{ab}=d_h.
\end{aligned}
\end{equation}
Here $k_{ab}$ is the number of copies of each block, and all channels encode the same token pose.
We use $\rho_V=\rho$ in~\cref{eq:qk_pe} and~\cref{eq:vo_pe}.
Our main configuration uses one copy each of $\rho_{01},\rho_{10},\rho_{11},\rho_{12},\rho_{21},\rho_{22},\rho_{23},\rho_{32}$, totaling $d_h=64$ channels.
Each token is encoded independently, retaining $O(n)$ positional overhead for $n$ tokens and avoiding repeated encoding for each query view.

%% file: sec/4_experiment.tex
\section{Experiments}
\label{sec:experiment}

We evaluate RigidPE on novel-view synthesis with two architectures (\cref{sec:nvs}).
We then examine its design choices, efficiency, feature organization, and numerical stability (\cref{sec:ablations_analysis}), and test its applicability to stereo depth estimation, camera estimation, and spatial cognition (\cref{sec:more_applications}).

\subsection{Novel-View Synthesis}
\label{sec:nvs}

\paragraph{Settings.}
We evaluate novel-view synthesis on DL3DV~\cite{DL3DV} and RealEstate10K~\cite{RE10K} for real scenes, and Objaverse~\cite{Objaverse} for objects.
Each sample contains $N_s=8$ source images $\mathcal I_s$ and $N_t=4$ target images $\mathcal I_t$.
We use $252\times252$ images with $14\times14$ patches and report PSNR, SSIM~\cite{SSIM}, and LPIPS~\cite{LPIPS} on the target views.
Each attention layer has 12 heads with $d_h=64$ channels per head.
Training uses 8 NVIDIA H200 GPUs, a global batch size of 256, and AdamW~\cite{AdamW} with a peak learning rate of $2\times10^{-4}$.
Decoder-only models are trained for 30k steps, except RayRoPE and URoPE, which use 20k because of their longer training time per step; encoder-decoder models use 20k steps.

Following the alternating attention designs of VGGT, DA3, and $\pi^3$~\cite{VGGT,DA3,Pi3}, our camera estimator $\mathcal E_{\rm cam}$ uses six pairs of local self-attention layers within each image and global self-attention layers across views.
It processes source and target RGB images to estimate camera intrinsics $K_c$ and camera-to-world poses $T_c$.
The source and target camera sets $\mathcal C_s,\mathcal C_t$ are estimated on DL3DV and RealEstate10K, and taken from ground truth on Objaverse, bypassing the estimator.
The reconstruction model synthesizes target images $\widehat{\mathcal I}_t$ from source RGB and both camera sets.
Our reconstruction loss $\mathcal L_{\rm rec}$ combines pixel and perceptual terms; $\mathcal L_{\rm camera}$ supervises camera predictions during joint training.
Model details and loss definitions are provided in the appendix.

\paragraph{Baselines.}
For decoder-only models, we compare RigidPE with Pl\"ucker ray embeddings~\cite{LVSM} at the input and the attention encodings PRoPE~\cite{PRoPE}, RayRoPE~\cite{RayRoPE}, URoPE~\cite{URoPE}, and SCoPE~\cite{SCoPE}.
These attention baselines require camera or ray coordinates, which scene latent tokens lack, so they do not directly apply to the encoder-decoder architecture.
We therefore compare with Pl\"ucker, Sinusoidal from RayZer~\cite{RayZer}, and 2D RoPE from Open-Rayzer, an unofficial RayZer reimplementation.\footnote{\url{https://github.com/ou524u/Open-Rayzer}}
RigidPE uses RGB source embeddings, while baselines retain their ray inputs.
We apply both QK-PE and VO-PE with the default representation specified in \cref{sec:rigidpe}
for both model architectures.

\begin{figure*}[t]
    \centering
    \includegraphics[width=0.95\linewidth]{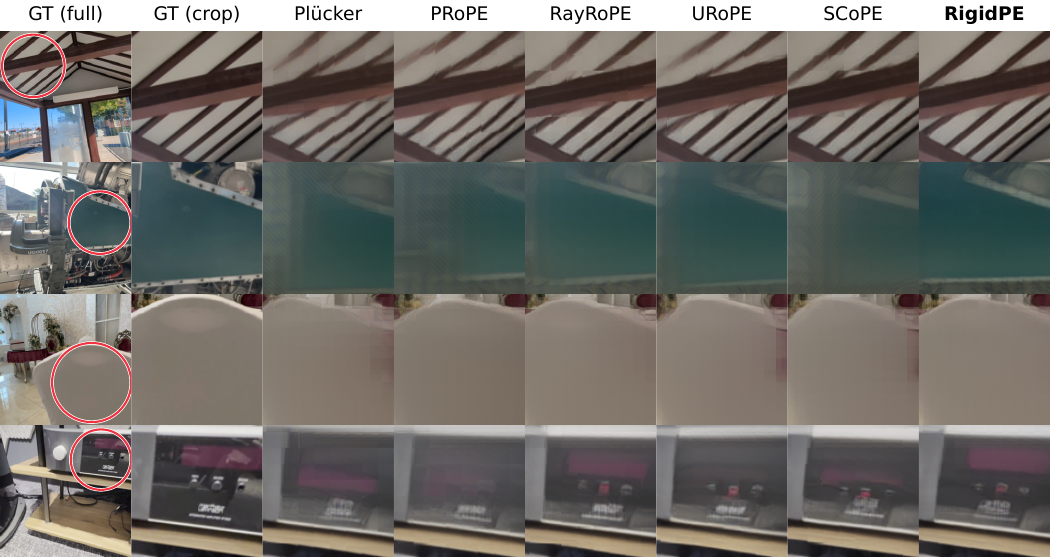}
    \caption{\textbf{Comparison of decoder-only models on DL3DV.} RigidPE synthesizes sharper details.}
    \label{fig:dl3dv_example}
\end{figure*}
\paragraph{Decoder-only model.}
Following LVSM~\cite{LVSM}, our decoder-only model $F$ directly synthesizes target views as
$\widehat{\mathcal I}_t=F(\mathcal I_s,\mathcal C_s,\mathcal C_t)$. It concatenates source RGB patch tokens with target tokens that embed patches of the three-channel unit-ray map in the target camera's local coordinates.
Source and target cameras determine the patch poses used by RigidPE through \cref{eq:token_pose}.
The concatenated sequence passes through 24 global self-attention layers, and a linear head maps the final target features to RGB patches, which are assembled into the synthesized images.

As shown in \cref{tab:nvs_decoder_only}, RigidPE outperforms all baselines in PSNR, SSIM, and LPIPS on every evaluated dataset.
The gains span real scenes and synthetic objects under both estimated and ground-truth cameras, supporting the effectiveness of token-level $\mathrm{SE}(3)$ encoding across these settings.
\cref{fig:dl3dv_example} illustrates the visual improvements on DL3DV: RigidPE preserves clearer structural boundaries and finer textures, as seen in the roof beams and object patterns, with less blur and distortion.
Together, the quantitative and qualitative results demonstrate the benefit of encoding each patch as a posed rigid body for integrating geometry and appearance across views.
RigidPE also requires substantially less time per training step and less GPU memory than RayRoPE and URoPE, achieving better synthesis quality at a lower computational cost.


\begin{table}[t]
\centering
\caption{Ablation study results.}
\label{tab:ablation}
\setlength{\tabcolsep}{4pt}
\renewcommand{\arraystretch}{0.8}
\begin{tabular}{l|ccc}
\toprule
Method
& PSNR $\uparrow$
& SSIM $\uparrow$
& LPIPS $\downarrow$ \\
\midrule
higher order  & \underline{25.40} & \underline{0.7948} & \underline{0.1794} \\
low order     & 25.29 & 0.7922 & 0.1802 \\
homogeneous   & 25.09 & 0.7837 & 0.1909 \\
w/o VO-PE     & 25.00 & 0.7783 & 0.1987 \\
w/ local cam   & \textbf{25.47} & \textbf{0.7959} & \textbf{0.1766} \\
\bottomrule
\end{tabular}
\end{table}

\paragraph{Encoder-decoder model.}
Following the scene-latent architectures of LVSM~\cite{LVSM} and RayZer~\cite{RayZer}, an encoder $E$ aggregates source observations into scene latents $\mathcal Z$, which a decoder $D$ uses to synthesize target views:
$\mathcal Z=E(\mathcal I_s,\mathcal C_s),
\widehat{\mathcal I}_t=D(\mathcal Z,\mathcal C_t)$.
The encoder and decoder each use 12 global self-attention layers.
The encoder jointly processes source image tokens and learned latent tokens.
For RigidPE, each latent carries a feature $z_m$ and an $\mathrm{SE}(3)$ pose $g_m^{\rm lat}$, both updated by the encoder.
The resulting scene representation $\mathcal Z=\{(z_m,g_m^{\rm lat})\}_{m=1}^{M}$ supplies the latent features and their positions to the decoder.
The decoder jointly processes these latents and target local-ray tokens with RigidPE, then maps the final target features to RGB patches.
Latent pose initialization and updates are detailed in the appendix.

\cref{tab:nvs_encoder_decoder} shows that RigidPE surpasses Pl\"ucker, Sinusoidal, and 2D RoPE across all reconstruction metrics on both datasets.
The gains persist when source observations are compressed into scene latents, demonstrating that the same $\mathrm{SE}(3)$ encoding extends effectively from image patches to learned latent tokens.
By assigning poses to both, RigidPE provides a common geometric interface for scene aggregation and target-view decoding.
Together, the results from both architectures demonstrate its applicability to direct interactions between image tokens and reconstruction through scene latents.

\begin{figure}[t]
    \centering
    \includegraphics[width=\linewidth]{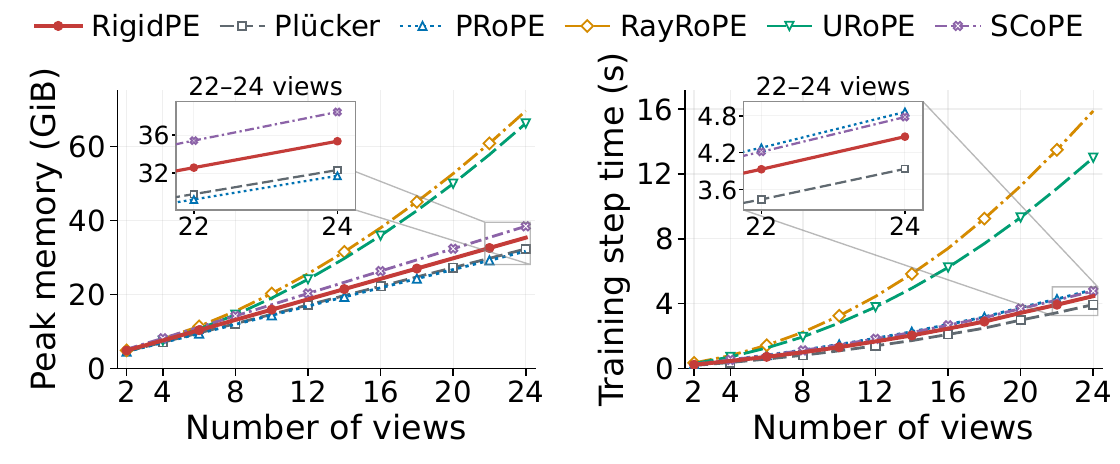}
    \caption{\textbf{Runtime and memory scaling.}
    RigidPE avoids the steep cost growth of query-view projection methods as the number of views increases.}
    \label{fig:multiview_cost}
\end{figure}

\subsection{Ablations and Analysis}
\label{sec:ablations_analysis}

\paragraph{Ablations.}
We isolate the contributions of representation order, VO-PE, and local ray inputs using the decoder-only model on DL3DV with the training setup in \cref{sec:nvs}.
In \cref{tab:ablation}, \emph{higher order} uses the default representation in \cref{sec:rigidpe}, \emph{low order} uses $\rho_{11}^{\oplus4}\oplus\rho_{10}^{\oplus5}\oplus\rho_{01}^{\oplus5}$, and \emph{homogeneous} uses $\rho_{10}^{\oplus16}$.
All retain 64 channels per head.
Quality improves from homogeneous to low-order and higher-order representations, showing that richer group representations strengthen geometric modeling at fixed feature width.
The \emph{w/o VO-PE} variant removes the value and output transformations while retaining QK-PE; its degradation across all metrics confirms that geometry also benefits information aggregation.
The \emph{w/ local cam} variant concatenates camera-local ray directions $d_{\rm cam}$ to source RGB inputs.
Its modest improvement shows that local-ray inputs complement RigidPE, which already supplies effective geometry through attention.

\paragraph{Runtime and memory efficiency.}
We assess how computational cost grows with view count using the decoder-only network, excluding the camera estimator.
On a single H200, we use a batch size of 32 and activation checkpointing, varying the total source and target views from 2 to 24 in increments of 2 with an equal split.
We measure full training-step time and peak GPU memory.
In \cref{fig:multiview_cost}, RigidPE remains close to Pl\"ucker, PRoPE, and SCoPE, while the runtime and memory of RayRoPE and URoPE grow much faster.
Their projection into each query camera requires separate encodings of the same tokens for every query view, repeating feature transformations and enlarging intermediate tensors.
RigidPE's $\mathrm{SE}(3)$ transformations encode each token independently of the query view, so its encoding is reused across query views.
The widening cost gap highlights the scaling limitation of query-view projection and the efficiency of RigidPE when processing more views.

\begin{figure}[t]
    \centering
    \includegraphics[width=\linewidth]{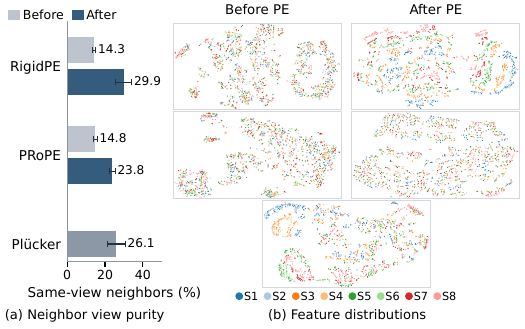}
    \caption{\textbf{View organization through positional encoding.}
    View purity (a) and t-SNE (b) support a stronger separation of content and position through RigidPE's explicit group transformations.}
    \label{fig:view_organization}
\end{figure}
\begin{figure}
    \centering
    \includegraphics[width=1\linewidth]{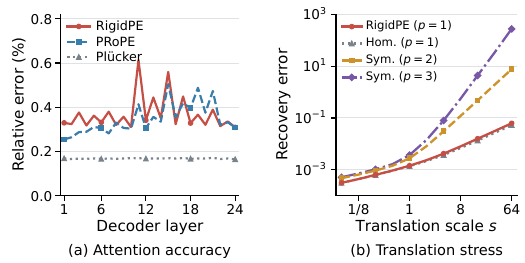}
    \caption{\textbf{Numerical stability.}
    (a) Attention error; (b) sensitivity to translation scale.
    RigidPE maintains small numerical errors, while higher-degree translation terms amplify sensitivity to scale.}
    \label{fig:numerical_stability}
\end{figure}

\paragraph{Content learning and geometric encoding.}
We examine how RigidPE's $\mathrm{SE}(3)$ transformations separate content learning from geometric encoding.
We compare Q/K/V features before and after encoding using view purity: the percentage of a token's 30 nearest neighbors in the original feature space that share its source view.
\cref{fig:view_organization}(a) averages this measure across Q/K/V and shows a larger increase under RigidPE than PRoPE.
The t-SNE visualizations~\cite{tSNE} in \cref{fig:view_organization}(b), colored by source view, reveal the corresponding change: RigidPE features mix across views before encoding and form view-specific bands afterward.
PRoPE shows a weaker transition, while Pl\"ucker features already form view-specific groups and have no Q/K/V positional transform.
These quantitative and qualitative results support a stronger separation of content and position under RigidPE.
Explicit group transformations establish view-related structure, reducing the need for content features to encode view identity.
This division can preserve feature capacity for appearance, helping explain the improved reconstruction quality.

\paragraph{Numerical stability.}
We examine whether non-orthogonal group transformations compromise numerical reliability.
For matched pre-encoding Q/K/V, we compare BF16 attention outputs with FP64 recomputation, including both QK-PE and VO-PE.
\cref{fig:numerical_stability}(a) shows that RigidPE maintains small local errors throughout the decoder, comparable in magnitude to PRoPE.
We then apply group transformations and their inverses to shared 64-dimensional random features in BF16 and measure the relative recovery error.
We vary translation magnitude $s=\|t\|_2$ and the maximum translation degree $p$, using symmetric powers of homogeneous matrices to construct quadratic and cubic terms.
In \cref{fig:numerical_stability}(b), higher-degree translation terms cause much faster error growth as $s$ increases, while linear translation dependence yields slower growth.
Together, these results support the numerical reliability of RigidPE and motivate at-most-linear translation dependence while retaining richer rotational structure.

\begin{table*}[t]
\centering
\caption{Stereo depth estimation results on RGBD, Scenes11, and SUN3D. \textbf{*}The ``Sq rel'' metric is less reliable on the RGBD dataset due to the imperfect depth and camera pose~\cite{DeMoN,PRoPE}.}
\label{tab:depth_estimation}
\setlength{\tabcolsep}{3pt}
\renewcommand{\arraystretch}{0.95}
\resizebox{\textwidth}{!}{%
\begin{tabular}{l|cccc|cccc|cccc}
\toprule
\multirow{2}{*}{Method}
& \multicolumn{4}{c|}{RGBD}
& \multicolumn{4}{c|}{Scenes11}
& \multicolumn{4}{c}{SUN3D} \\
\cmidrule(lr){2-5}
\cmidrule(lr){6-9}
\cmidrule(lr){10-13}
& Abs rel $\downarrow$
& Sq rel\textbf{*} $\downarrow$
& RMSE $\downarrow$
& RMSE log $\downarrow$
& Abs rel $\downarrow$
& Sq rel $\downarrow$
& RMSE $\downarrow$
& RMSE log $\downarrow$
& Abs rel $\downarrow$
& Sq rel $\downarrow$
& RMSE $\downarrow$
& RMSE log $\downarrow$ \\
\midrule
UniMatch
& 0.1070 & 0.1321 & 0.6148 & \underline{0.1686}
& 0.0518 & 0.0613 & 0.4935 & 0.1047
& 0.1201 & 0.0835 & 0.3662 & 0.1561 \\
+ PRoPE
& \underline{0.0975} & 0.1859 & \underline{0.5487} & 0.1691
& 0.0434 & 0.0542 & 0.4059 & 0.0921
& 0.1067 & 0.0606 & 0.3155 & 0.1378 \\
+ RayRoPE
& 0.0982 & 0.1883 & 0.5594 & 0.1698
& \underline{0.0396} & \underline{0.0462} & \underline{0.3869} & \underline{0.0882}
& \textbf{0.1017} & \underline{0.0567} & \textbf{0.3081} & \underline{0.1368} \\
+ RigidPE
& \textbf{0.0962} & 0.1830 & \textbf{0.5464} & \textbf{0.1674}
& \textbf{0.0393} & \textbf{0.0441} & \textbf{0.3794} & \textbf{0.0881}
& \underline{0.1021} & \textbf{0.0560} & \underline{0.3094} & \textbf{0.1359} \\
\bottomrule
\end{tabular}%
}
\end{table*}

\begin{table}[t]
\centering
\caption{Camera estimation results.}
\label{tab:camera_estimation}
\setlength{\tabcolsep}{4pt}
\renewcommand{\arraystretch}{0.95}
\begin{tabular}{l|ccccc}
\toprule
Method
& RRE $\downarrow$
& RTEA $\downarrow$
& RTE $\downarrow$
& ATE $\downarrow$
& LFE $\downarrow$ \\
\midrule
None       & 13.18 & 21.02 & 0.2827 & 0.1881 & 0.0301 \\
Sinusoidal & \underline{12.56} & 19.30 & \underline{0.2626} & 0.1775 & 0.0287 \\
2D RoPE    & 13.03 & \underline{19.27} & 0.2631 & \underline{0.1726} & \underline{0.0276} \\
RigidPE    & \textbf{11.49} & \textbf{17.65} & \textbf{0.2417} & \textbf{0.1651} & \textbf{0.0273} \\
\bottomrule
\end{tabular}
\end{table}

\subsection{More Applications}
\label{sec:more_applications}

\paragraph{Stereo depth estimation.}
This task predicts a dense depth map from two images with known cameras.
We adopt UniMatch~\cite{UniMatch}, which combines a CNN encoder, six self/cross-attention blocks, and depth matching followed by propagation and upsampling.
RigidPE uses the known camera geometry to encode Q/K/V/O in both self- and cross-attention of the feature transformer.
All variants share the same optical-flow pretraining and are jointly trained on RGBD~\cite{RGBD}, Scenes11~\cite{DeMoN}, and SUN3D~\cite{SUN3D} for 100k steps with AdamW, a global batch size of 80 image pairs, and a peak learning rate of $4\times10^{-4}$.
We measure absolute relative error (Abs Rel), squared relative error (Sq Rel), and root mean squared error in depth (RMSE) and log-depth (RMSE log).

\cref{tab:depth_estimation} shows that RigidPE improves UniMatch on most metrics and outperforms PRoPE across all three datasets.
It leads on every metric in Scenes11 and remains competitive with RayRoPE on SUN3D, supporting the effectiveness of geometric feature encoding for dense depth prediction.

\paragraph{Camera estimation.}
We independently train the NVS camera estimator on DL3DV to predict camera poses and focal lengths from images.
All variants are trained from scratch for 40k steps using AdamW, a global batch size of 256, a peak learning rate of $2\times10^{-4}$, and 2--24 views per sample.
RigidPE is applied only to local attention: patch rays use training-set mean focal lengths, and all token translations are zero.
The representations therefore reduce to direct sums of Wigner-$D$ rotation matrices.
We report angular errors of relative rotation (RRE) and translation direction (RTEA), relative translation-vector error (RTE), aligned camera-trajectory error (ATE), and log-focal error (LFE).

As shown in \cref{tab:camera_estimation}, RigidPE achieves the lowest errors across all reported metrics, outperforming conventional 2D RoPE and Sinusoidal encoding.
Its advantage when encoding only within-image geometry demonstrates its value for single-view feature modeling and suggests potential for single-view tasks.

\begin{table}[t]
\centering
\caption{Spatial cognition results.}
\label{tab:spatial_cognition}
\setlength{\tabcolsep}{3pt}
\renewcommand{\arraystretch}{0.95}
\resizebox{\columnwidth}{!}{%
\begin{tabular}{l|cccccc}
\toprule
Method
& 5-views
& 9-views
& 17-views
& Mean
& time (s)
& mem GiB \\
\midrule
Pl\"ucker & 87.80\% & 94.50\% & 97.20\% & 93.20\% & \textbf{0.40} & \underline{12.2} \\
PRoPE    & 92.80\% & 96.90\% & 98.50\% & 96.10\% & 0.49 & \textbf{11.8} \\
RayRoPE  & \underline{93.50\%} & \underline{97.60\%} & \textbf{99.20\%} & \underline{96.80\%} & 1.06 & 36.8 \\
URoPE    & 92.60\% & 97.10\% & 98.90\% & 96.20\% & 0.95 & 37.4 \\
RigidPE  & \textbf{94.30\%} & \textbf{97.80\%} & \underline{99.10\%} & \textbf{97.00\%} & \underline{0.45} & 16.7 \\
\bottomrule
\end{tabular}%
}
\end{table}

\paragraph{Spatial cognition.}
Following PRoPE~\cite{PRoPE} and  MOCHI~\cite{MOCHI}, we identify an inconsistent image--camera pair in a DL3DV sequence after one camera pose is replaced with an incorrect one.
An LVSM-style~\cite{LVSM} six-layer transformer jointly processes all image tokens; scalar token predictions are averaged within each view to identify the inconsistent pair.
RigidPE encodes the supplied camera geometry in all global attention layers.
We train from scratch with 5--17 views, AdamW, a global batch size of 256, and a peak learning rate of $2\times10^{-4}$ for 20k steps; RayRoPE and URoPE use 12k steps because of their longer training time per step.
We report identification accuracy with 5, 9, and 17 views and its mean across these settings.

In \cref{tab:spatial_cognition}, RigidPE achieves the highest mean accuracy and leads at the smaller view counts, while requiring less time per training step and less GPU memory than RayRoPE and URoPE.
These results extend its benefits from reconstruction to reasoning about geometric consistency between images and cameras.

Task-specific sampling, losses, representation settings, and metric computation are detailed in the appendix.

%% file: sec/5_conclusion.tex
\section{Conclusion}
\label{sec:conclusion}

We presented RigidPE, which treats each token as a rigid body with an $\mathrm{SE}(3)$ pose and encodes attention feature channels using general group representations.
Independent token transformations unify geometry within and across views with exact relative encoding and linear positional overhead.
Our representation construction extends beyond homogeneous matrices, with ablations supporting richer geometric encodings.
Experiments on novel-view synthesis, camera and depth estimation, and spatial cognition demonstrate broad improvements with favorable computational scaling.
Feature analysis supports a division between content learning and geometric encoding.
These results establish $\mathrm{SE}(3)$ token positions as a general basis for geometric attention.

\section*{LLM Usage Statement}
We primarily used LLMs to assist with technical discussions, code debugging, and language editing during the preparation of this work. Specifically, it was used to help clarify technical concepts, identify potential implementation issues, and improve the grammar and clarity of selected passages in the manuscript. All suggestions and generated content were critically reviewed and validated. We take full responsibility for the methodology, theory, implementation, and experimental results presented in this work.

%% file: supp.tex
\clearpage
\maketitlesupplementary

\section*{Overview}
\begin{itemize}[itemsep=1pt, parsep=5pt]
    \item Proof, Convention, and Implementation~\ref{app:sec:proof_convention_implementation}
    \begin{itemize}
        \item Proof~\ref{app:sec:proof}
        \item Convention~\ref{app:sec:convention}
        \item Implementation~\ref{app:sec:implementation}
    \end{itemize}
    
    \item Model Details~\ref{app:sec:model_details}
    \begin{itemize}
        \item Camera Estimator~\ref{app:sec:camera_estimator}
        \item Decoder-Only Model~\ref{app:sec:decoder_only}
        \item Encoder-Decoder Model~\ref{app:sec:encoder_decoder}
        \item Stereo Depth Estimation Model~\ref{app:sec:stereo_depth}
        \item Spatial Cognition Model~\ref{app:sec:spatial_cognition}
    \end{itemize}
    
    \item Related Work Details~\ref{app:sec:related_work_details}
    \begin{itemize}
        \item Group-Based Positional Encoding~\ref{app:sec:group_view}
        \item Connections to Existing Methods~\ref{app:sec:existing_encodings}
    \end{itemize}

    \item More Experimental Results~\ref{app:sec:more_experimental_results}
    \begin{itemize}
        \item Additional Novel-View Synthesis Results~\ref{app:sec:additional_nvs}
        \item Content Learning and Geometric Encoding~\ref{app:sec:feature_organization}
        \item Numerical Stability~\ref{app:sec:numerical_stability}
        \item Additional Qualitative Results~\ref{app:sec:qualitative_results}
    \end{itemize}
    
    \item Limitations~\ref{app:sec:limitations}
\end{itemize}

\appendix
\input{sec/A_proof_convention_implementation}
\input{sec/B_model_details}
\input{sec/C_related_work_details}
\input{sec/D_more_experimental_results}
\input{sec/E_limitations}

%% file: sec/A_proof_convention_implementation.tex
\section{Proof, Convention, and Implementation}
\label{app:sec:proof_convention_implementation}

We provide the proof and full equivalence criteria for \cref{thm:linear_se3} in \cref{app:sec:proof}, specify the coordinate, basis, and coupling conventions in \cref{app:sec:convention}, and describe the implementation and computational cost in \cref{app:sec:implementation}.
Throughout, representations are finite-dimensional, real, and continuous, and equivalence means a fixed change of basis independent of the group element.

\subsection{Proof}
\label{app:sec:proof}

\paragraph{Translation generators.}
Let $D(R)=\rho(R,0)$ and $U(t)=\rho(I_3,t)$.
The translation subgroup is additive, so $U(t+u)=U(t)U(u)$.
The correspondence between one-parameter matrix groups and matrix exponentials~\cite{LieGroups} gives
\begin{equation}
\label{app:eq:generators}
\begin{aligned}
U(t)&=\exp\!\bigl(N(t)\bigr),
\quad N(t)=\sum_{r\in\{x,y,z\}}t_rN_r,\\
N_r&=\left.\frac{d}{ds}U(se_r)\right|_{s=0},
\quad [N_r,N_s]=0.
\end{aligned}
\end{equation}
Here $e_r$ is a Cartesian unit vector and $[A,B]=AB-BA$.
Conjugating translations by rotations gives the remaining compatibility condition:
\begin{equation}
\label{app:eq:generator_covariance}
N(Rt)=D(R)N(t)D(R)^{-1}.
\end{equation}
Since $(R,t)=(I_3,t)(R,0)$, these identities yield $\rho(R,t)=\exp(N(t))D(R)$.
Conversely, any rotation representation $D$ and commuting generators satisfying \cref{app:eq:generator_covariance} define a representation: their product is $\exp(N(t+Ru))D(RS)$ for group elements $(R,t)$ and $(S,u)$.
These are the generator conditions used in the main text.

\paragraph{Rotation representations and couplings.}
We use three standard facts about $\mathrm{SO}(3)$.
First, averaging a positive inner product over this compact group gives an invariant inner product, so every invariant subspace has an invariant complement~\cite{CompactReps}.
Second, its real irreducible representations are the spaces $V_\ell$ of dimension $2\ell+1$, for integers $\ell\geq0$~\cite{AngularMomentum}.
They can be realized by real harmonic homogeneous polynomials of degree $\ell$; their complexifications remain irreducible.
Thus Schur's lemma gives $\operatorname{Hom}_{\mathrm{SO}(3)}(V_b,V_a)=0$ for $a\ne b$ and $\operatorname{End}_{\mathrm{SO}(3)}(V_a)=\mathbb R I$~\cite{AngularMomentum}.
Finally, the Clebsch--Gordan decomposition is multiplicity-free:
\begin{equation}
\label{app:eq:cg_decomposition}
V_1\otimes V_b\cong\bigoplus_{a=|1-b|}^{b+1}V_a.
\end{equation}
This is the integer-order case of the angular-momentum addition rule~\cite{AngularMomentum}.
Consequently, a nonzero equivariant linear map $V_1\otimes V_b\to V_a$ exists exactly when $|a-b|\leq1$ and $a+b\geq1$, and is unique up to a nonzero real scalar.
We fix one such map for each allowed pair and write its action as $C^{\mathrm{CG}}_{ab}(t)$.

\paragraph{Block form and completeness.}
Assume now that translations act as $U(t)=I+P(t)$, where $P$ is linear.
The translation group law and rotation conjugation imply
\begin{equation}
\label{app:eq:linear_translation_conditions}
\begin{aligned}
P(t)P(u)&=0,\\
P(Rt)&=D(R)P(t)D(R)^{-1}.
\end{aligned}
\end{equation}
In particular, $P(t)=N(t)$ and every product $N_rN_s$ vanishes.
Conversely, these vanishing products make the exponential exactly $I+N(t)$, giving at most linear translation dependence for all $t$.

Define the common kernel $\mathcal T=\bigcap_t\ker P(t)$.
\cref{app:eq:linear_translation_conditions} makes $\mathcal T$ rotation-invariant and places every image $\operatorname{Im}P(t)$ inside $\mathcal T$.
Choose a rotation-invariant complement $\mathcal S$ using complete reducibility.
In $V=\mathcal T\oplus\mathcal S$, the matrices take the form
\begin{equation}
\label{app:eq:triangular_form}
D(R)=\begin{pmatrix}D_T(R)&0\\0&D_S(R)\end{pmatrix},
\quad
P(t)=\begin{pmatrix}0&C(t)\\0&0\end{pmatrix}.
\end{equation}
Therefore
\begin{equation}
\label{app:eq:representation_form}
\begin{aligned}
\rho_A(R,t)&=(I+P(t))D(R)\\
&=\begin{pmatrix}D_T(R)&C(t)D_S(R)\\0&D_S(R)\end{pmatrix}.
\end{aligned}
\end{equation}
Rotation covariance requires $C(Rt)=D_T(R)C(t)D_S(R)^{-1}$.

Decompose the two rotation modules as
\begin{equation}
\label{app:eq:multiplicity_spaces}
\begin{aligned}
\mathcal T&=\bigoplus_a M_a\otimes V_a,
&M_a&=\mathbb R^{m_a},\\
\mathcal S&=\bigoplus_b N_b\otimes V_b,
&N_b&=\mathbb R^{n_b},
\end{aligned}
\end{equation}
where only finitely many multiplicities are nonzero.
The rotation actions are $D_T=\bigoplus_a I_{m_a}\otimes D^{(a)}$ and $D_S=\bigoplus_b I_{n_b}\otimes D^{(b)}$.
Linearity and covariance of $C$ are equivalent to equivariance of the map $t\otimes s\mapsto C(t)s$ from $V_1\otimes\mathcal S$ to $\mathcal T$.
Applying \cref{app:eq:cg_decomposition} to each pair of copies gives
\begin{equation}
\label{app:eq:coupling_factorization}
[C(t)]_{ab}=A_{ab}\otimes C^{\mathrm{CG}}_{ab}(t),
\qquad A_{ab}:N_b\to M_a.
\end{equation}
Disallowed pairs have $A_{ab}=0$.
Once the CG maps are fixed, these matrices describe every possible coupling without further parameters.

Conversely, any such collection $A_{ab}$ defines a linear, rotation-equivariant $C(t)$.
The associated $P(t)$ in \cref{app:eq:triangular_form} satisfies $P(t)P(u)=0$ by its block structure.
Hence
\begin{equation}
\label{app:eq:group_law}
\begin{aligned}
\rho_A(R,t)\rho_A(S,u)
&=(I+P(t))(I+P(Ru))D(RS)\\
&=(I+P(t+Ru))D(RS)\\
&=\rho_A(RS,t+Ru).
\end{aligned}
\end{equation}
Its matrices are invertible because $(I+P(t))^{-1}=I-P(t)$.
This proves the block construction and its completeness.

\paragraph{Faithfulness.}
If all $A_{ab}=0$, translations act trivially, so the representation is not faithful.
If some $A_{ab}\ne0$, then $C\not\equiv0$.
The kernel of the equivariant map $t\mapsto C(t)$ is a rotation-invariant subspace of the irreducible standard module $V_1$.
It must therefore be zero, making this map injective.
Suppose $\rho_A(R,t)=I$.
Its diagonal blocks give $D_T(R)=I$ and $D_S(R)=I$, while the upper-right block gives $C(t)=0$, hence $t=0$.
Covariance then gives $C(Ru)=C(u)$ for every $u$.
Injectivity implies $Ru=u$ for every $u$, so $R=I_3$.
Thus faithfulness is equivalent to at least one nonzero coupling matrix.

\paragraph{Indecomposability.}
For a nonzero coupling, the precise condition on the multiplicity spaces is that
\begin{equation}
\label{app:eq:idempotent_criterion}
\begin{gathered}
E_a^2=E_a,\qquad F_b^2=F_b,\\
E_aA_{ab}=A_{ab}F_b\quad\text{for all }a,b
\end{gathered}
\end{equation}
has only the all-zero solution and the all-identity solution.
Here $E_a\in\operatorname{End}(M_a)$ and $F_b\in\operatorname{End}(N_b)$ are projections, not necessarily orthogonal.
Their images and kernels give the simultaneous direct-sum decomposition excluded in \cref{thm:linear_se3}.

To prove the criterion, recall that a representation decomposes if and only if its commutant contains a projection other than $0$ and $I$: the image and kernel of that projection are complementary invariant subspaces.
Any nontrivial solution of \cref{app:eq:idempotent_criterion} supplies such a projection,
\begin{equation}
\label{app:eq:block_projection}
E=\operatorname{diag}\!\left(
\bigoplus_a E_a\otimes I_{V_a},\,
\bigoplus_b F_b\otimes I_{V_b}\right).
\end{equation}
Thus indecomposability requires the stated criterion.

For sufficiency, start with a constructed representation satisfying it.
Let $\mathcal K=\bigcap_t\ker C(t)\subseteq\mathcal S$.
This subspace is rotation-invariant, so there is a rotation-equivariant projection $F:\mathcal S\to\mathcal K$.
Schur's lemma gives $F=\bigoplus_b F_b\otimes I_{V_b}$.
Since $C(t)F=0$, the matrices $E_a=0$ and these $F_b$ satisfy \cref{app:eq:idempotent_criterion}.
The all-identity solution is excluded because the nonzero coupling implies $\mathcal T\ne0$.
Consequently $F=0$, and
\begin{equation}
\label{app:eq:intrinsic_kernel}
\mathcal K=0,\qquad \bigcap_t\ker P(t)=\mathcal T.
\end{equation}

Now let $E$ be any projection commuting with the representation.
It preserves the intrinsic subspace in \cref{app:eq:intrinsic_kernel}, and therefore has the form
\begin{equation}
\label{app:eq:general_projection}
E=\begin{pmatrix}E_T&B\\0&E_S\end{pmatrix}.
\end{equation}
Commutation with rotations gives $E_T=\bigoplus_a E_a\otimes I_{V_a}$ and $E_S=\bigoplus_b F_b\otimes I_{V_b}$.
The diagonal blocks of $E^2=E$ make $E_a,F_b$ projections, and commutation with translations gives $E_aA_{ab}=A_{ab}F_b$.
Thus both diagonal blocks are zero or both are identity.
In either case, the upper-right block of $E^2=E$ forces $B=0$.
Hence $E$ is $0$ or $I$, proving indecomposability.

\paragraph{Equivalence of constructions.}
For two faithful, indecomposable constructions with the fixed rotation bases and CG maps, equivalence holds exactly when their multiplicities agree and there exist invertible matrices $U_a:M_a\to\widetilde M_a$ and $W_b:N_b\to\widetilde N_b$ such that
\begin{equation}
\label{app:eq:equivalence}
\widetilde A_{ab}=U_aA_{ab}W_b^{-1}\quad\text{for all }a,b.
\end{equation}
Indeed, any intertwining isomorphism $Q$ must preserve the intrinsic common kernel in \cref{app:eq:intrinsic_kernel}, so
\begin{equation}
\label{app:eq:intertwiner}
Q=\begin{pmatrix}U&B\\0&W\end{pmatrix},\qquad
\begin{aligned}
U&=\bigoplus_a U_a\otimes I_{V_a},\\
W&=\bigoplus_b W_b\otimes I_{V_b}.
\end{aligned}
\end{equation}
The block forms follow from rotation equivariance and Schur's lemma, which also force matching multiplicities.
The identity $QP(t)=\widetilde P(t)Q$ becomes $UC(t)=\widetilde C(t)W$, yielding \cref{app:eq:equivalence}.
The block $B$ does not enter this identity; changing the rotation-invariant complement introduces no additional equivalence relation.
Conversely, matrices satisfying \cref{app:eq:equivalence} give an intertwiner $Q=\operatorname{diag}(U,W)$.
This completes the classification asserted in \cref{thm:linear_se3}.

The blocks $\rho_{ab}$ used by RigidPE have a single one-dimensional multiplicity space on each side and a nonzero scalar coupling.
The only scalar projections are $0$ and $1$, and \cref{app:eq:idempotent_criterion} forces them to agree.
Every allowed $\rho_{ab}$ is therefore faithful and indecomposable.
Their direct sums provide the full head representation.

\subsection{Convention}
\label{app:sec:convention}

\paragraph{Coordinates and patch centers.}
We use column vectors and camera-to-world or token-to-world poses $g=(R,t)$, acting as $x_{\mathrm{world}}=Rx_{\mathrm{local}}+t$.
Camera axes point right, down, and forward.
For a square image of side $H$ and patch size $s$, pixel centers are at half-integer coordinates.
The patch in row $r$ and column $k$, indexed from zero, has homogeneous center
\begin{equation}
\label{app:eq:patch_center}
p_i=\bigl((k+\tfrac12)s,\,(r+\tfrac12)s,\,1\bigr)^\top.
\end{equation}
Patches are ordered row by row.
Intrinsics use the same pixel coordinates; our implementation uses principal point $(H/2,H/2)$ and focal lengths in pixels.
The unit ray is $d_i=K_c^{-1}p_i/\|K_c^{-1}p_i\|$.

\paragraph{Minimum rotation.}
For completeness, the minimum-angle construction in the main text follows directly from the axis-angle formula.
Let $\theta=\arccos(e_z^\top d_i)$.
For any rotation $Q$ with angle $\phi\in[0,\pi]$ and unit axis $u$, Rodrigues' formula gives
\begin{equation}
\label{app:eq:minimum_angle_bound}
e_z^\top Qe_z
=\cos\phi+(1-\cos\phi)(u^\top e_z)^2
\geq\cos\phi.
\end{equation}
If $Qe_z=d_i$, this implies $\phi\geq\theta$.
For $0<\theta<\pi$, equality is attained by the rotation through $\theta$ around $(e_z\times d_i)/\sin\theta$.
Substitution into Rodrigues' formula yields
\begin{equation}
\label{app:eq:minimal_rotation}
Q_i=I_3+A_i+\frac{A_i^2}{1+e_z^\top d_i},
\qquad A_i=[e_z\times d_i]_\times.
\end{equation}
At $d_i=e_z$, this gives $Q_i=I_3$.
Forward-facing pinhole rays have $e_z^\top d_i>0$, so the denominator is positive and the antipodal ambiguity does not arise.
The token pose is $(R_cQ_i,t_c)$.

\paragraph{Real basis and feature order.}
We use the orthonormal real basis of \texttt{e3nn} version 0.5.8~\cite{e3nn}, with $D^{(0)}(R)=1$ and $D^{(1)}(R)=R$ in Cartesian order $(x,y,z)$.
Higher-order coordinates retain the library's ordering and signs, with no additional permutation or rescaling.
As a concrete example, a symmetric traceless matrix $S$ has $V_2$ coordinates
\begin{equation}
\label{app:eq:degree_two_basis}
\begin{pmatrix}
\sqrt2 S_{xz}\\
\sqrt2 S_{xy}\\
(2S_{yy}-S_{xx}-S_{zz})/\sqrt6\\
\sqrt2 S_{yz}\\
(S_{zz}-S_{xx})/\sqrt2
\end{pmatrix}.
\end{equation}
This coordinate map preserves the Frobenius norm, and $D^{(2)}(R)$ represents $S\mapsto RSR^\top$.
The recurrence in \cref{app:sec:implementation} fixes the higher-order basis consistently with the same library coefficients.
In every $\rho_{ab}$ block, the $V_a$ coordinates precede the $V_b$ coordinates.
Thus the point, adjoint, and plane blocks use $(x,s)$, $(v,\omega)$, and $(s,n)$, respectively, with plane equation $n^\top x=s$.

\paragraph{CG indexing, signs, and normalization.}
For an allowed pair $(a,b)$, define
\begin{equation}
\label{app:eq:cg_tensor}
\begin{gathered}
G^{(a,b)}=\texttt{wigner\_3j}(1,b,a),\\
\sum_{r,j,i}\bigl(G^{(a,b)}_{rji}\bigr)^2=1.
\end{gathered}
\end{equation}
The three axes index the translation coordinate $r$, the input coordinate $j$ in $V_b$, and the output coordinate $i$ in $V_a$.
We retain the sign returned by \texttt{e3nn} and define
\begin{equation}
\label{app:eq:cg_scaling}
\begin{aligned}
\relax [C_{ab}(t)]_{ij}&=s_{ab}\sum_{r=1}^3t_rG^{(a,b)}_{rji},\\
s_{ab}&=
\begin{cases}
\sqrt{2\max(a,b)+1},&a\ne b,\\
\sqrt{b(b+1)(2b+1)},&a=b.
\end{cases}
\end{aligned}
\end{equation}
All scale factors are positive.
These conventions give $C_{10}(t)=t$, $C_{01}(t)=t^\top$, and $C_{11}(t)=[t]_\times$, where $[t]_\times x=t\times x$.
The descending and ascending couplings satisfy $C_{b+1,b}(t)=C_{b,b+1}(t)^\top$.
For example, $C_{12}(t)$ maps the coordinates of $S$ in \cref{app:eq:degree_two_basis} to $St$.
The same-order coupling is the infinitesimal rotation action,
\begin{equation}
\label{app:eq:same_order_coupling}
C_{bb}(t)=\left.\frac{d}{d\varepsilon}
D^{(b)}\!\left(\exp(\varepsilon[t]_\times)\right)
\right|_{\varepsilon=0}.
\end{equation}
These identities specify the sign and geometric scale of the translation terms.
We take $C^{\mathrm{CG}}_{ab}=C_{ab}$ when instantiating the theorem.
A different nonzero normalization of a CG map can be absorbed into the corresponding $A_{ab}$, so it does not change the classification.
The numerical implementation uses the fixed normalization above.

\paragraph{Head layouts.}
Each head contains $64$ channels.
The higher-order layout concatenates $\rho_{01},\rho_{10},\rho_{11},\rho_{12},\rho_{21},\rho_{22},\rho_{23},\rho_{32}$ in that order.
The low-order layout concatenates four copies of $\rho_{11}$, five of $\rho_{10}$, and five of $\rho_{01}$; the homogeneous layout uses sixteen copies of $\rho_{10}$.
All heads use the same layout within a model; our default configuration uses this representation for both QK-PE and VO-PE.
The CG coefficients and block scales are fixed.
Higher order here refers to the rotation order; translation remains linear in all three layouts.

\subsection{Implementation}
\label{app:sec:implementation}

\paragraph{Batched representation construction.}
We obtain fixed CG tensors from \texttt{e3nn} once and register them as non-trainable buffers.
For each batch of rotations, we evaluate the Wigner-$D$ matrices by a polynomial recurrence.
Let $B_\ell$ have entries
\begin{equation}
\label{app:eq:rotation_projector}
[B_\ell]_{k,ru}=\sqrt{2\ell+1}\,
\texttt{wigner\_3j}(1,\ell-1,\ell)_{ruk}.
\end{equation}
Its rows are orthonormal, and for $\ell\geq2$,
\begin{equation}
\label{app:eq:wigner_recurrence}
D^{(\ell)}(R)=B_\ell
\bigl(R\otimes D^{(\ell-1)}(R)\bigr)B_\ell^\top,
\end{equation}
starting from $D^{(0)}=1$ and $D^{(1)}=R$.
This is the restriction of the tensor-product rotation to its order-$\ell$ component.
We evaluate it with tensor contractions, without materializing the Kronecker product or extracting Euler angles.
Translation couplings are linear combinations of three constant matrices, so a single small matrix multiplication computes all distinct $C_{ab}(t)$ for a batch.
Repeated blocks and heads reuse the same rotation and coupling factors.

Each representation block and its inverse are assembled analytically.
Writing $D_a=D^{(a)}(R)$ and $D_b=D^{(b)}(R)$, the inverse is
\begin{equation}
\label{app:eq:analytic_inverse}
\rho_{ab}(R,t)^{-1}=
\begin{pmatrix}
D_a^\top&-D_a^\top C_{ab}(t)\\
0&D_b^\top
\end{pmatrix}.
\end{equation}
Thus no numerical matrix inversion is required.
The factors and block products are computed in FP32 before the completed matrices are cast to the feature-transform precision, BF16 in our default configuration.

\begin{figure}[t]
    \centering
    \includegraphics[width=\linewidth]{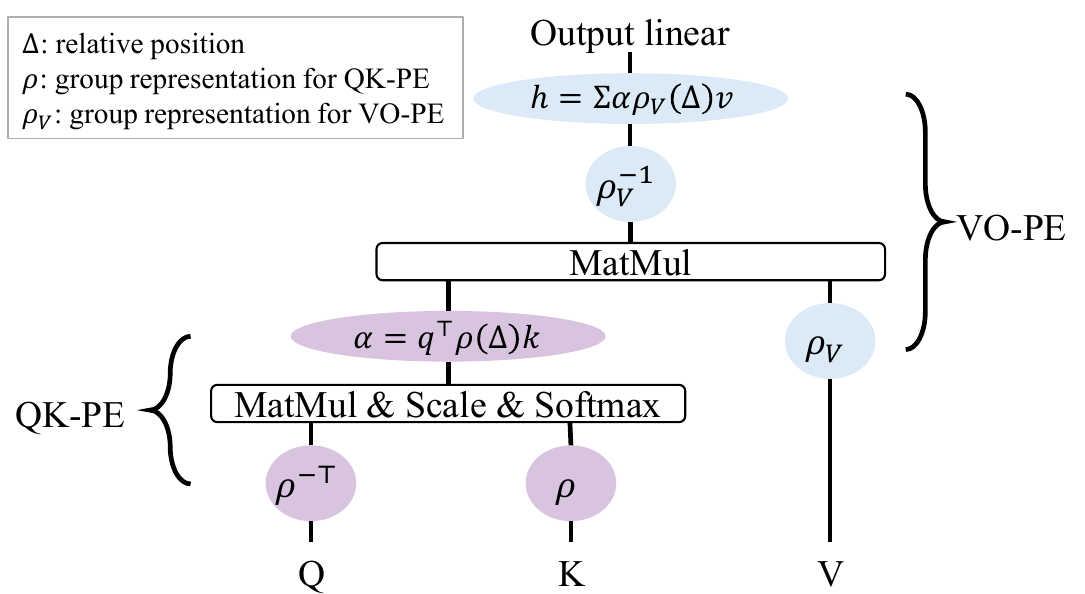}
    \caption{\textbf{Group transformations introduce relative geometry into both attention weights and value aggregation.}
    QK-PE and VO-PE surround standard attention with per-token transforms; we use $\rho_V=\rho$.}
    \label{app:fig:qkvo_pe}
\end{figure}

\paragraph{Caching and feature transforms.}
For fixed token poses, we construct the direct-sum matrices and their inverses once before the attention stack, then reuse them across layers and heads within that forward pass.
The cache preserves gradients to the poses and is rebuilt on the next forward pass.
When a latent pose changes between encoder layers, only its corresponding matrices need to be recomputed.
\cref{app:fig:qkvo_pe} shows where these matrices act.
For each token, QK-PE applies $\rho(g_i)^{-\top}$ to the normalized query and $\rho(g_i)$ to the normalized key.
VO-PE applies $\rho(g_i)$ to the value and $\rho(g_i)^{-1}$ to the attention output before the learned output projection.
Keys and values are concatenated along the head axis for a shared batched multiplication.
The decoder-only implementation uses ordinary dense $64\times64$ matrix multiplications, including the zero entries between representation blocks, and retains the standard attention backend.
\cref{app:alg:rigidpe} summarizes this computation; batch and head axes are omitted for readability.

\begin{algorithm}[t]
\caption{RigidPE with cached dense representations}
\label{app:alg:rigidpe}
\begin{algorithmic}
\Require Token poses $\{(R_i,t_i)\}$, block layout $\{(a,b,k_{ab})\}$, fixed CG tensors
\Statex \textit{Once per forward pass for fixed poses:}
\ForAll{tokens $i$ in parallel}
    \State $D_0\gets1$; $D_1\gets R_i$
    \For{$\ell=2,\ldots,\max_{a,b}\{a,b\}$}
        \State $D_\ell\gets B_\ell(R_i\otimes D_{\ell-1})B_\ell^\top$
    \EndFor
    \ForAll{distinct blocks $(a,b)$}
        \State $C\gets C_{ab}(t_i)$ using \cref{app:eq:cg_scaling}
        \State $M_{ab}\gets\left(\begin{smallmatrix}D_a&CD_b\\0&D_b\end{smallmatrix}\right)$
        \State $Z_{ab}\gets\left(\begin{smallmatrix}D_a^\top&-D_a^\top C\\0&D_b^\top\end{smallmatrix}\right)$
    \EndFor
    \State $M_i\gets\bigoplus_{a,b}M_{ab}^{\oplus k_{ab}}$
    \State $Z_i\gets\bigoplus_{a,b}Z_{ab}^{\oplus k_{ab}}$
    \State Cache $M_i,Z_i$ in the transform precision
\EndFor
\Statex \textit{At each attention layer:}
\State Compute $\bar q_i,\bar k_i,v_i$ by projections and QK-Norm
\State $\hat q_i\gets Z_i^\top\bar q_i$; $\hat k_i\gets M_i\bar k_i$; $\hat v_i\gets M_iv_i$
\State $o_i\gets\operatorname{Attention}(\hat q,\hat k,\hat v)_i$
\State $\hat h_i\gets Z_io_i$
\State Concatenate heads and apply the output projection
\end{algorithmic}
\end{algorithm}

\begin{figure}[t]
    \centering
    \includegraphics[width=\linewidth]{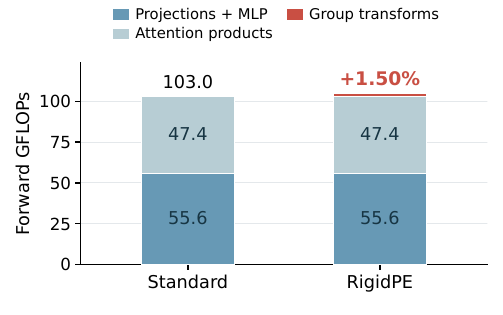}
    \caption{\textbf{Dense group transforms add only a small fraction of the block's arithmetic cost.}
    Forward FLOPs for one decoder block with eight source views and four targets: RigidPE adds $1.50\%$, while attention and learned projections account for most computation.}
    \label{app:fig:flops}
\end{figure}

\paragraph{Computational cost.}
We count the dominant matrix multiplications in one forward pass of a full self-attention transformer block, with one multiply-add counted as two FLOPs.
Let $n$ be the token count, $d$ the model width, $d_h$ the head dimension, and $r$ the MLP expansion ratio.
The QKV and output projections cost $8nd^2$, the two attention products cost $4n^2d$, and the two MLP projections cost $4rnd^2$.
The standard block and the additional dense QK-PE/VO-PE transforms therefore cost
\begin{equation}
\label{app:eq:flops}
\begin{aligned}
F_{\mathrm{standard}}&=(8+4r)nd^2+4n^2d,\\
F_{\mathrm{PE}}&=4\cdot2n\frac{d}{d_h}d_h^2=8ndd_h.
\end{aligned}
\end{equation}
The relative overhead is
\begin{equation}
\label{app:eq:flops_ratio}
\frac{F_{\mathrm{PE}}}{F_{\mathrm{standard}}}
=\frac{2d_h}{(2+r)d+n}.
\end{equation}
It decreases with sequence length because the group transforms scale linearly in $n$, while attention includes a quadratic term.
For our $d=768$, $d_h=64$, and $r=4$, the overhead is below $2.78\%$ for any positive $n$.
With eight source views and four targets, $324$ patches per view, and five auxiliary tokens per source view, $n=3928$ and the overhead is $1.50\%$.
\cref{app:fig:flops} shows the corresponding breakdown.
This calculation excludes elementwise operations and the one-time pose-to-matrix construction, which is shared across the stack; it describes arithmetic cost rather than measured latency.
Our implementation uses standard PyTorch operations without custom kernels, leaving room to reduce matrix storage and memory traffic through block-aware or fused transforms.

%% file: sec/B_model_details.tex
\section{Model Details}
\label{app:sec:model_details}

\begin{figure*}[t]
    \centering
    \includegraphics[width=\textwidth]{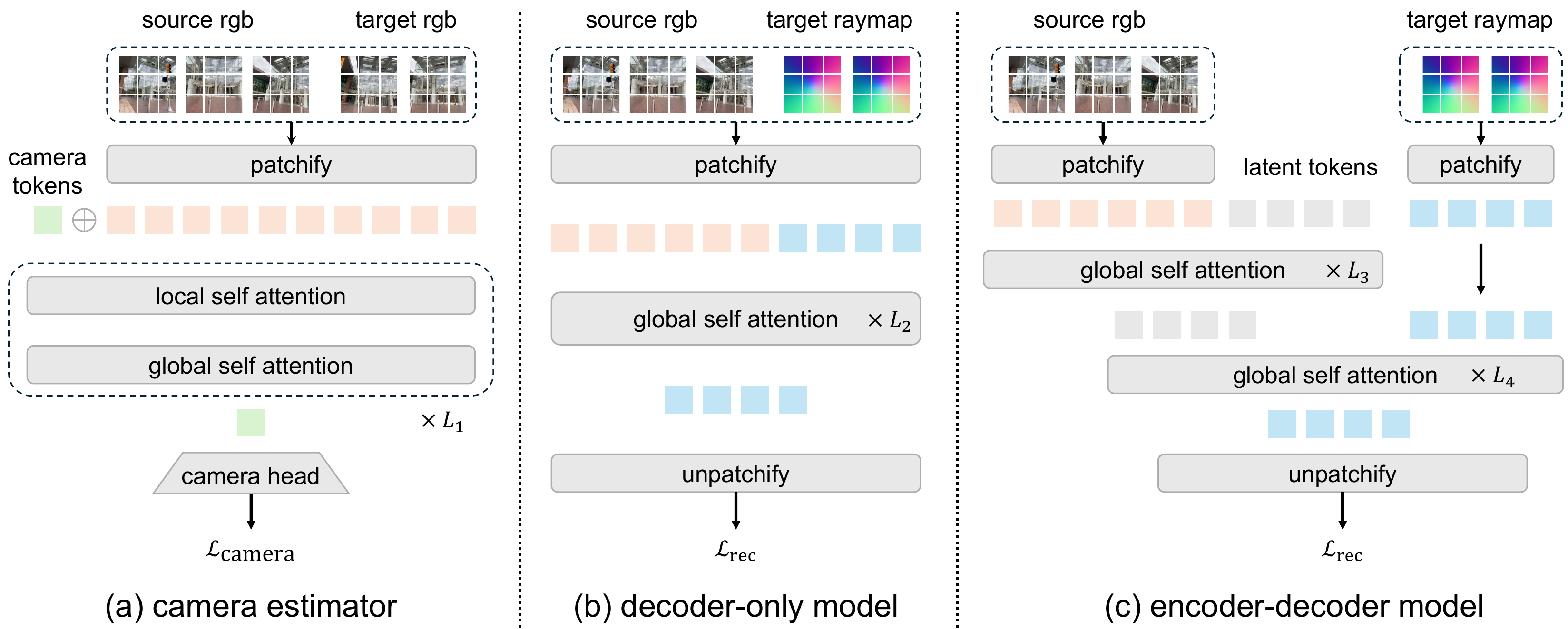}
    \caption{\textbf{Architectures used for novel-view synthesis.}
    (a) The camera estimator processes source and target images with alternating local and global attention to predict their cameras.
    (b) The decoder-only model jointly processes source RGB tokens and target local-ray tokens to synthesize target images.
    (c) The encoder-decoder model first aggregates source observations into scene latents, then combines them with target local-ray tokens for synthesis.
    RigidPE assigns poses to image tokens and, in (c), to the learned latents.}
    \label{app:fig:nvs_architecture}
\end{figure*}

We describe the camera estimator and two reconstruction architectures used for novel-view synthesis (NVS), followed by the models for stereo depth estimation and spatial cognition.
\cref{app:fig:nvs_architecture} summarizes the NVS pipeline; the camera estimator is also evaluated independently.
The camera, reconstruction, and spatial cognition transformers use 768-dimensional features, 12 attention heads with 64 channels each, and an MLP expansion ratio of four.
Their input images are center-cropped to squares and resized to $252\times252$, with focal lengths adjusted accordingly, yielding $18\times18$ patches of size $14\times14$.
RGB inputs use ImageNet normalization, while ray channels retain their geometric values.
All poses follow the column-vector, camera-to-world convention in \cref{app:sec:convention}.
The group representations and their implementation are specified in \cref{app:sec:convention,app:sec:implementation}.

\subsection{Camera Estimator}
\label{app:sec:camera_estimator}

\paragraph{Architecture.}
Following the alternating attention designs of VGGT~\cite{VGGT}, DA3~\cite{DA3}, and $\pi^3$~\cite{Pi3}, the estimator applies six pairs of local and global self-attention layers ($L_1=6$ in \cref{app:fig:nvs_architecture}).
Local attention processes each image separately; global attention processes all views jointly.
Each view contains its patch tokens, a CLS token, four register tokens, and a camera token.
Patch positions are shared across views, and the final camera token is read by a two-layer MLP with hidden width 768 and a SiLU activation.
In NVS, the backbone is initialized from DINOv2 ViT-B/14 with registers~\cite{DINOv2} and optimized jointly with reconstruction.
The independently evaluated camera models are initialized from scratch.

For the standalone RigidPE variant, both QK-PE and VO-PE are applied in local attention only.
Since the cameras are unknown, patch rays are constructed using the per-axis arithmetic mean focal lengths of the processed training images.
Each view uses an identity camera rotation and zero translation for this encoding, and special tokens use the identity pose.
Thus $g_i=(Q_i,0)$, and the representations reduce to direct sums of Wigner-$D$ matrices.
Global attention receives no camera-dependent positional transform.
The camera estimator used by NVS retains its learned image positional embeddings; RigidPE in that experiment is applied in the reconstruction network.

\paragraph{Camera parameterization.}
For each view $c$, the head predicts two three-dimensional rotation vectors, a camera center $\widehat t_c$, and two log-focal residuals.
The rotation vectors are residuals around the first two columns of $I_3$; Gram--Schmidt orthonormalization and their cross product give $\widehat R_c\in\mathrm{SO}(3)$.
The focal lengths are
\begin{equation}
\label{app:eq:camera_focal}
\log\widehat f_{c,r}
=\log\bar f_r+a\tanh(\Delta\ell_{c,r}/a),
\qquad r\in\{x,y\},
\end{equation}
where $\bar f_r$ is the training-set mean focal length and $a=\log 8$ bounds the residual.
The principal point is fixed at the image center.
The output layer is initialized with standard deviation $10^{-6}$ and zero bias, placing initial predictions near the identity rotation, zero center, and mean focal lengths.

\paragraph{Supervision.}
Camera supervision uses relative poses, removing dependence on a common world-frame rotation and translation.
We write $(R_c,t_c,f_c)$ for ground-truth cameras and use hats for predictions.
For $N$ views, define the ordered pairs $\mathcal P=\{(c,d):c\ne d\}$ and
\begin{equation}
\label{app:eq:camera_relative}
R_{cd}=R_c^\top R_d,
\qquad u_{cd}=R_c^\top(t_d-t_c).
\end{equation}
Predicted relative quantities are defined analogously.
We normalize translation using the root mean squared pairwise baseline,
\begin{equation}
\label{app:eq:camera_scale}
\begin{aligned}
s(t)&=\left(\frac{1}{|\mathcal P|}
    \sum_{(c,d)\in\mathcal P}\|t_d-t_c\|_2^2\right)^{1/2},\\
\bar u_{cd}&=u_{cd}/\max(s(t),10^{-8}),\\
\widehat{\bar u}_{cd}&=\widehat u_{cd}/\max(s(\widehat t),10^{-2}).
\end{aligned}
\end{equation}
Let $\theta_{cd}$ be the rotation angle of $R_{cd}^\top\widehat R_{cd}$ in radians and $e_{cd}=\|\widehat{\bar u}_{cd}-\bar u_{cd}\|_2$.
With the Huber penalty
\begin{equation}
\label{app:eq:huber}
h_\delta(x)=
\begin{cases}
\tfrac12x^2,& |x|\leq\delta,\\
\delta(|x|-\tfrac12\delta),& |x|>\delta,
\end{cases}
\end{equation}
the camera loss is
\begin{equation}
\label{app:eq:camera_loss}
\begin{aligned}
\mathcal L_{\rm camera}
&=\frac{1}{|\mathcal P|}\sum_{(c,d)\in\mathcal P}
    \bigl[h_\delta(\theta_{cd})+h_\delta(e_{cd})\bigr]\\
&\quad+\frac{0.1}{2N}\sum_{c=1}^{N}\sum_{r\in\{x,y\}}
    h_\delta(\log\widehat f_{c,r}-\log f_{c,r}),
\end{aligned}
\end{equation}
with $\delta=0.1$ for all terms.
This normalization is used for camera supervision and evaluation; it does not rescale the predicted poses passed to the reconstruction network.

\paragraph{Training and evaluation.}
For standalone camera estimation, DL3DV is split into 9,115 training scenes and 1,013 test scenes.
We sample 2--24 views per training group, retaining the endpoints of a temporal window and sampling the remaining frames inside it.
The minimum window span is 25 frames; the maximum increases from 32 to 128 over the first 5k steps, and view order is shuffled.
Training uses AdamW~\cite{AdamW}, a global batch size of 256, and 40k steps.
The learning rate warms up to $2\times10^{-4}$ over 2k steps and then decays by a cosine schedule to $2\times10^{-5}$.
Test groups are fixed, with one group per scene and view counts distributed across 2--24.

For $n_p=N(N-1)/2$ unordered camera pairs, we report
\begin{equation}
\label{app:eq:camera_metrics}
\begin{aligned}
\mathrm{RRE}&=\frac{180}{\pi n_p}\sum_{c<d}\theta_{cd},\\
\mathrm{RTEA}&=\frac{180}{\pi n_p}\sum_{c<d}
    \arccos\!\frac{\widehat{\bar u}_{cd}^{\top}\bar u_{cd}}
    {\|\widehat{\bar u}_{cd}\|_2\|\bar u_{cd}\|_2},\\
\mathrm{RTE}&=\frac{1}{n_p}\sum_{c<d}
    \|\widehat{\bar u}_{cd}-\bar u_{cd}\|_2,\\
\mathrm{LFE}&=\frac{1}{2N}\sum_{c=1}^{N}\sum_{r\in\{x,y\}}
    \left|\log\frac{\widehat f_{c,r}}{f_{c,r}}\right|.
\end{aligned}
\end{equation}
RRE and RTEA are in degrees.
For camera centers $\bar t_c,\widehat{\bar t}_c$ normalized using the respective denominators in \cref{app:eq:camera_scale},
\begin{equation}
\label{app:eq:camera_ate}
\mathrm{ATE}=\sqrt{\frac{1}{N}\sum_{c=1}^{N}
    \|Q^*\widehat{\bar t}_c+b^*-\bar t_c\|_2^2},
\end{equation}
where $Q^*\in\mathrm{SO}(3)$ and $b^*\in\mathbb R^3$ minimize the squared center error, without an additional scale fit.
Pairwise errors are averaged over all evaluated pairs, ATE over scenes, and LFE over all evaluated focal components.

\subsection{Decoder-Only Model}
\label{app:sec:decoder_only}

\paragraph{Architecture.}
Following LVSM~\cite{LVSM}, the reconstruction transformer jointly processes eight source views and four target views through 24 global self-attention layers ($L_2=24$).
On DL3DV and RealEstate10K, the camera estimator receives all twelve RGB images and supplies their predicted cameras.
Only source RGB enters the reconstruction transformer; target inputs contain local unit-ray maps generated from the predicted focal lengths.
On Objaverse, ground-truth cameras replace the estimator.
Predicted cameras on the real-scene datasets are passed to reconstruction without centering or rescaling.

For RigidPE, source patches embed RGB and target patches embed the three-channel local ray map.
The source local-ray ablation additionally concatenates $d_{\rm cam}$ to RGB.
Source views retain one CLS token and four register tokens, whose RigidPE poses equal the camera pose; target views contain patch tokens only.
Separate learned source and target patch-position embeddings are shared across views.
We use RMS normalization of queries and keys before their geometric transformations and the higher-order layout from \cref{app:sec:convention} for both QK-PE and VO-PE.
A final LayerNorm, linear projection, and sigmoid produce $14\times14$ RGB patches in $[0,1]$, which are assembled into each target image.

The twelve DINOv2 blocks initialize layers $1,3,\ldots,23$; the intervening blocks are newly initialized with zero residual LayerScale coefficients.
The source patch embedding and learned positions are also initialized from DINOv2, while the target ray embedding and RGB prediction head are newly initialized.
All parameters are optimized during NVS training.
The Pl\"ucker baseline embeds world-ray directions and moments together with source RGB and uses these six ray channels for targets.
The other attention baselines retain local ray inputs; their positional operators are described in \cref{app:sec:related_work_details}.

\paragraph{Supervision.}
Let $\langle\cdot\rangle$ denote the mean over target views, pixels, and channels.
Following LVSM~\cite{LVSM}, we combine a pixel loss with a frozen VGG-19 perceptual loss:
\begin{equation}
\label{app:eq:nvs_loss}
\begin{aligned}
\mathcal L_{\rm rec}
&=\left\langle(\widehat{\mathcal I}_t-\mathcal I_t)^2\right\rangle
  +0.2\mathcal L_{\rm perc},\\
\mathcal L_{\rm NVS}
&=\mathcal L_{\rm rec}+0.1\mathcal L_{\rm camera}.
\end{aligned}
\end{equation}
The perceptual term follows LVSM's MatConvNet VGG-19 implementation, including its input preprocessing and weighted absolute differences of image and intermediate feature activations.
It is distinct from the LPIPS metric used for evaluation.
The camera term is given in \cref{app:eq:camera_loss} and is omitted when ground-truth cameras are supplied.
Reconstruction gradients also propagate through the estimated cameras.

\paragraph{Training and evaluation.}
DL3DV training excludes the RayZer benchmark scenes, RealEstate10K uses its training/test split, and Objaverse uses an object-disjoint split with 2,000 test objects.
For each training sample, we choose a temporal window, retain its two endpoints, and sample ten interior frames.
The endpoints and six sampled interior frames form the source set; the remaining four frames are targets.
The window-span range increases linearly over the first 10k steps: from $[24,32]$ to $[32,48]$ on DL3DV, from $[32,64]$ to $[64,128]$ on RealEstate10K, and from $[24,32]$ to $[48,64]$ along the rendered sequence on Objaverse.
DL3DV decoder-only training rejects groups whose raw pairwise baseline RMS lies outside $[0.01,20]$.

Training uses eight H200 GPUs, a global batch size of 256, and AdamW with 1k warmup steps to $2\times10^{-4}$, followed by cosine decay to $2\times10^{-5}$.
RigidPE, Pl\"ucker, PRoPE, and SCoPE use 30k steps; RayRoPE and URoPE use 20k because of their longer training time per step.
The reconstruction transformer uses BF16 mixed precision and activation checkpointing.
Evaluation uses fixed eight-source/four-target groups shared across methods.
We compute metrics on RGB images in $[0,1]$: PSNR from imagewise mean squared error, SSIM~\cite{SSIM} with an $11\times11$ Gaussian window, and LPIPS~\cite{LPIPS} with its VGG backbone.
Each metric is computed per target image and then averaged over the test set.

\subsection{Encoder-Decoder Model}
\label{app:sec:encoder_decoder}

\paragraph{Architecture.}
Following the scene-latent designs of LVSM~\cite{LVSM} and RayZer~\cite{RayZer}, the encoder aggregates source observations into $M=1500$ latent tokens, and the decoder combines these latents with target local-ray tokens.
Both modules contain twelve global self-attention layers ($L_3=L_4=12$).
The encoder uses the same source tokenization as \cref{app:sec:decoder_only}, with all twelve blocks initialized from DINOv2; the decoder is initialized from scratch.
Each latent contains a feature $z_m$ and a pose $g_m^{\rm lat}=(R_m,t_m)$.
Source image tokens and latent tokens interact in the encoder, which updates latent features and poses.
The decoder jointly processes all latent and target tokens with full attention, updating features while keeping the supplied poses fixed.
Its image readout matches the decoder-only model.

\paragraph{Latent initialization and updates.}
The initial latent features and poses are learned parameters shared across scenes.
Features are initialized from $\mathcal N(0,0.02^2)$.
For rotation, we use the 24 orientation-preserving signed permutation matrices as canonical frames: 120 latents start from the identity and 60 from each remaining frame.
Each canonical rotation $R_m^0$ receives a learned local axis-angle residual $\omega_m$, giving $R_m=R_m^0\exp([\omega_m]_\times)$.
The components of $\omega_m$ and $t_m$ are initialized from $\mathcal N(0,0.1^2)$.

Each encoder block updates a latent pose after both its attention and MLP branches.
A linear head predicts a six-dimensional increment, multiplied elementwise by a learned scale initialized to zero.
For an increment $(a,b)\in\mathbb R^3\times\mathbb R^3$, define
\begin{equation}
\label{app:eq:latent_bound}
\begin{aligned}
B_\tau(x)&=\frac{x}{\sqrt{1+\|x\|_2^2/\tau^2}},\\
\delta\omega&=B_{0.2}(a),\qquad\delta t=B_{0.1}(b).
\end{aligned}
\end{equation}
The pose is then updated by right composition:
\begin{equation}
\label{app:eq:latent_update}
R_m^+=R_m\exp([\delta\omega]_\times),
\qquad t_m^+=t_m+R_m\delta t.
\end{equation}
These bounds limit each rotational update to 0.2 radians and each local translation update to 0.1.
The attention branch predicts its increment from the aggregated latent feature before the output projection.
For the MLP branch, a zero-initialized linear projection of $\operatorname{vec}([R_m\mid t_m])$ is added before the hidden activation, and the activated hidden feature predicts the second increment.
The next attention layer uses the updated pose.
Source image poses remain fixed throughout the encoder.

\paragraph{Supervision.}
Latent poses receive gradients through RigidPE and reconstruction, without direct pose supervision.
The image and camera losses are those in \cref{app:eq:nvs_loss}.
On DL3DV, the camera estimator is jointly optimized; on Objaverse, ground-truth cameras are used.

\paragraph{Training and evaluation.}
We use the eight-source/four-target sampling, image processing, learning-rate schedule, global batch size, and reconstruction metrics in \cref{app:sec:decoder_only}, and train for 20k steps.
The Pl\"ucker comparison retains the encoder-decoder design with ray embeddings.
The Sinusoidal and 2D RoPE comparisons follow the original model structures of RayZer~\cite{RayZer} and Open-Rayzer, respectively; Open-Rayzer is an unofficial implementation.\footnote{\url{https://github.com/ou524u/Open-Rayzer}}

\subsection{Stereo Depth Estimation Model}
\label{app:sec:stereo_depth}

\paragraph{Architecture.}
We adopt the single-scale UniMatch depth model~\cite{UniMatch}: a CNN produces 128-dimensional features at $1/8$ resolution, followed by six self/cross-attention blocks, depth matching, propagation, and upsampling.
RigidPE is added to QK-PE and VO-PE in both self- and cross-attention, while retaining UniMatch's additive sinusoidal positions and subsequent depth modules.
Feature-grid cell centers define rays using the supplied intrinsics; choosing the reference camera as the world frame determines both views' token poses.
Each 128-dimensional feature uses two copies of our 64-dimensional higher-order layout, retaining UniMatch's single 128-dimensional attention dot product and softmax.
The geometric transforms are computed in FP32.
Further architectural details follow UniMatch.

\paragraph{Supervision.}
We retain UniMatch's inverse-depth and gradient losses, each with weight 20.
The latter compares the magnitudes of neighboring inverse-depth differences in the horizontal and vertical directions.
The intermediate and final predictions receive weights 0.9 and 1, respectively.
Only valid ground-truth depths within $[0.5,10]$ contribute to training.

\paragraph{Training and evaluation.}
All variants start from the same optical-flow-pretrained UniMatch weights and train jointly on RGBD, SUN3D, and Scenes11 from the DeMoN data~\cite{DeMoN}, mixing their samples without dataset reweighting.
Following UniMatch~\cite{UniMatch}, Scenes11 depths and translations are both multiplied by 0.4 during preparation; RGBD and SUN3D retain their original scales.
Training uses image pairs, random resizing and cropping to $448\times576$, color augmentation, and corresponding intrinsics adjustments.
Depth matching uses 64 uniformly spaced inverse-depth candidates spanning depths $[0.5,10]$.
We train for 100k steps with a global batch size of 80 and AdamW, using a one-cycle schedule with peak learning rate $4\times10^{-4}$.
Evaluation follows UniMatch on each dataset separately, using valid depths in $(0.5,10)$ without scale alignment.
For ground-truth depth $z$ and prediction $\widehat z$, Abs Rel and Sq Rel average $|\widehat z-z|/z$ and $(\widehat z-z)^2/z$; RMSE and RMSE log are root mean squared errors in depth and natural log-depth.
Metrics are computed per reference image and then averaged.

\subsection{Spatial Cognition Model}
\label{app:sec:spatial_cognition}

\paragraph{Architecture.}
Following PRoPE~\cite{PRoPE} and the consistency task of MOCHI~\cite{MOCHI}, the model identifies the inconsistent image--camera pair among a set of views.
An LVSM-style~\cite{LVSM} transformer jointly processes all patch tokens through six global self-attention layers, with no CLS or register tokens.
RigidPE and the attention baselines embed RGB concatenated with local unit rays; Pl\"ucker instead concatenates RGB with world-ray directions and moments.
All variants use learned image-position embeddings shared across views and are initialized from scratch.

For this task, each head allocates 32 channels to $\rho_{11}^{\oplus2}\oplus\rho_{10}^{\oplus3}\oplus\rho_{01}^{\oplus2}$ and 32 channels to 2D RoPE~\cite{RoPE,PRoPE} on patch-grid coordinates, with frequency base 100.
This block-diagonal transform is used for both QK-PE and VO-PE in all six layers.
The token poses are constructed from the supplied cameras, including the corrupted one.

\paragraph{Data construction.}
We use the scene-disjoint DL3DV split of \cref{app:sec:camera_estimator} and reserve 256 training scenes for validation.
For each group, we sample 18 candidate frames with constant intrinsics from a window spanning 64--128 frames, with a minimum gap of three frames between candidates.
We randomly choose one image to corrupt and a distinct candidate to supply its replacement pose.
The donor image is withheld, and the remaining candidates provide the reference views.
The resulting image--camera pairs are randomly permuted, so the corrupted pair has no fixed index.
Candidate groups are restricted to a raw pairwise baseline RMS in $[0.01,20]$ before selecting the corrupted pair; replacement poses are not filtered by their discrepancy.

\paragraph{Supervision.}
After a final LayerNorm, a shared linear head produces a scalar for each patch.
For view $c$ with $P=324$ patches, its score and classification loss are
\begin{equation}
\label{app:eq:spatial_loss}
\begin{aligned}
s_c&=\frac{1}{P}\sum_{i=1}^{P}(w^\top z_{c,i}+b),\\
\mathcal L_{\rm spatial}&=-\log\frac{\exp(s_y)}{\sum_{c=1}^{N}\exp(s_c)},
\end{aligned}
\end{equation}
where $y$ indexes the corrupted pair.
The predicted pair is $\arg\max_c s_c$.

\paragraph{Training and evaluation.}
The number of input views is sampled uniformly from 5--17 for each training batch.
We use a global batch size of 256 and AdamW, warming up for 1k steps to $2\times10^{-4}$ and then decaying by a cosine schedule to $2\times10^{-5}$.
Training lasts 20k steps, or 12k for RayRoPE and URoPE because of their longer training time per step.
Evaluation uses 5, 9, and 17 views, with ten fixed groups per test scene.
The corrupted image and donor pose are shared across these view counts, with additional reference views drawn from the same candidate group.
We average identification accuracy within each scene and then across scenes, and report the arithmetic mean of the three view-count accuracies.

%% file: sec/C_related_work_details.tex
\section{Related Work Details}
\label{app:sec:related_work_details}

We first review how group representations connect token positions to feature interactions, then describe existing encodings and their relation to RigidPE.
Throughout, vectors are columns and $T_c$ maps camera coordinates to world coordinates, as in the main text.

\subsection{Group-Based Positional Encoding}
\label{app:sec:group_view}

\paragraph{Positions and encodings.}
A group formulation separates the definition of position from its action on features~\cite{GTA,STRING,GRAPE}.
An absolute position is an element $g_i\in G$; the relative position from token $j$ to token $i$ is $\Delta_{ij}=g_i^{-1}g_j$.
For an additive coordinate group, these become $a_i\in\mathbb R^m$ and $a_j-a_i$; for rigid frames, they become $g_i\in\mathrm{SE}(3)$ and the relative rigid motion.
A matrix representation $\rho:G\to\mathrm{GL}(d_h,\mathbb R)$ specifies how this position acts on feature channels.
Using the QK-PE and VO-PE conventions of \cref{eq:qk_pe,eq:vo_pe}, the resulting interactions are
\begin{equation}
\label{app:eq:group_interactions}
\begin{aligned}
s_{ij}&=\bar q_i^\top\rho(\Delta_{ij})\bar k_j,\\
\hat h_i&=\sum_j\alpha_{ij}\rho_V(\Delta_{ij})v_j,
\end{aligned}
\end{equation}
where $\alpha_{ij}=\operatorname{softmax}_j(s_{ij}/\sqrt{d_h})$.
The representations $\rho$ and $\rho_V$ may differ.
The group law makes both positional operators independent of a common left global multiplication $g_i\mapsto g_0g_i$.

\paragraph{Expressivity.}
Different representations expose different functions of relative position to attention.
Expand a representation using scalar functions $\phi_r$ and constant matrices $B_r$:
\begin{equation}
\label{app:eq:positional_function_basis}
\begin{aligned}
\rho(\Delta)&=\sum_r\phi_r(\Delta)B_r,\\
s_{ij}&=\sum_r
\underbrace{\bigl(\bar q_i^\top B_r\bar k_j\bigr)}_{\text{content-dependent coefficient}}
\phi_r(\Delta_{ij}).
\end{aligned}
\end{equation}
Thus, even with fixed content features, attention can express positional dependence through the matrix entries of $\rho$.
For example, restrict a rigid motion to rotation $R_z(\theta)$ about one axis, with zero translation.
The homogeneous representation supplies only
$\operatorname{span}\{1,\cos\theta,\sin\theta\}$.
A block containing $D^{(2)}(R_z(\theta))$, such as $\rho_{22}$, also supplies $\cos2\theta$ and $\sin2\theta$, which cannot be obtained by any linear combination of the homogeneous entries.
More generally, $D^{(\ell)}$ supplies angular frequencies up to $\ell$, while our $\rho_{ab}$ blocks couple these angular functions to translation.
Higher orders therefore enrich the geometric functions available within each attention interaction.
Repeating a block adds content-dependent coefficients but introduces no new geometric functions.
The same expansion applies to the value transformations in \cref{app:eq:group_interactions}.

\paragraph{Coordinate representations.}
For a scalar position $a$, RoPE~\cite{RoPE} uses two-dimensional blocks
\begin{equation}
\label{app:eq:rotary_block}
\rho_\omega(a)=\operatorname{Rot}(\omega a),\qquad
\operatorname{Rot}(\theta)=
\begin{pmatrix}\cos\theta&-\sin\theta\\\sin\theta&\cos\theta\end{pmatrix}.
\end{equation}
Their relative action is $\operatorname{Rot}(\omega(a_j-a_i))$.
For $a\in\mathbb R^m$, replacing $\omega a$ by $\omega^\top a$ gives a representation of the additive coordinate group.
Axis-aligned frequencies recover axial RoPE; general frequency directions give mixed RoPE~\cite{RoPEViT}.
The frequencies and a common feature basis can also be learned, as in STRING~\cite{STRING}.
Each such block occupies two channels and contributes sine and cosine functions of one projected coordinate difference.

\paragraph{Rigid-motion representations.}
For $g=(R,t)\in\mathrm{SE}(3)$, the homogeneous representation is $\rho_{10}(g)=T$.
Its exterior powers provide familiar actions on points, lines, and planes:
\begin{equation}
\label{app:eq:exterior_representations}
\begin{aligned}
\text{points:}\quad&\Lambda^1T=T,\\
\text{lines:}\quad&\Lambda^2T\simeq\rho_{11}(g),\\
\text{planes:}\quad&\Lambda^3T\simeq T^{-\top}\simeq\rho_{01}(g).
\end{aligned}
\end{equation}
Here $\Lambda^kT$ acts on $k$-fold exterior products, and $\simeq$ denotes equivalence under a fixed change of basis.
The dimensions are four, six, and four, respectively.
For example, a plane covector $\eta$ satisfying $\eta^\top\tilde x=0$ transforms as $\eta\mapsto T^{-\top}\eta$ when homogeneous point coordinates transform as $\tilde x\mapsto T\tilde x$.
In the $(s,n)$ convention $n^\top x=s$, this gives precisely the $\rho_{01}$ block in \cref{eq:low_order_examples}.

Wigner-$D$ matrices instead represent rotational positions $R_i\in\mathrm{SO}(3)$, with relative action $D^{(\ell)}(R_i^\top R_j)$ on $2\ell+1$ channels~\cite{LieGroups,AngularMomentum}.
They also serve as rotation components in equivariant networks~\cite{TFN,SE3Transformer,e3nn}.
As representations of $\mathrm{SE}(3)$, pure Wigner-$D$ blocks ignore translation.
RigidPE's $\rho_{ab}$ blocks connect two rotation representations through $C_{ab}(t)$, yielding faithful, indecomposable rigid-motion representations with nontrivial translation action.

\paragraph{Other blocks and their composition.}
Other coordinate encodings introduce polynomial factors through Jordan blocks~\cite{JordanRoPE}, exponential scaling through XPos~\cite{XPos}, or hyperbolic functions through HoPE~\cite{HoPE}.
These extend the available positional functions beyond ordinary rotary phases; their scaling also affects feature magnitudes.
Representations can be assembled by direct sums or tensor products:
\begin{equation}
\label{app:eq:representation_composition}
\rho_{\oplus}(g)=\rho_1(g)\oplus\rho_2(g),\qquad
\rho_{\otimes}(g)=\rho_1(g)\otimes\rho_2(g).
\end{equation}
Direct sums allocate channels to different blocks, while tensor products introduce products of their matrix-entry functions.
If the blocks encode different positional attributes, the corresponding group can be their direct product.

\paragraph{Summary.} Positional encoding enriches feature interactions with functions of relative position, and group representations provide composable building blocks for these functions.
The central question is therefore: \emph{How should we define each token's position, and which combination of representations should fill the attention channels to maximize model expressivity?}

\subsection{Connections to Existing Methods}
\label{app:sec:existing_encodings}

We use the preceding distinction between positions and their encodings to describe the methods below.
Two limitations motivate RigidPE: coordinate encodings define positions through image-plane or ray coordinates, while geometric matrix encodings restrict rigid-motion transformations to homogeneous matrices and their variants.
RigidPE extends both choices by assigning each token an $\mathrm{SE}(3)$ pose and encoding it through general group representations.
For an image token $i$, let $c=c(i)$, $p_i=(u_i,v_i,1)^\top$, $a_i=(u_i,v_i)^\top$, and $d_i=K_c^{-1}p_i/\|K_c^{-1}p_i\|$.
Its world-space ray direction is $w_i=R_cd_i$ and its ray origin is $t_c$.

\paragraph{Sinusoidal embeddings and ray maps.}
Sinusoidal embeddings~\cite{Transformer} map coordinates to a vector $\gamma(a)=(\sin(\omega_ra),\cos(\omega_ra))_r$, applied componentwise for multidimensional positions.
The vector is projected and added to or concatenated with token features.
Ray maps similarly supply absolute ray coordinates, commonly the Pl\"ucker pair $\ell_i=(w_i,m_i)$ with $m_i=t_c\times w_i$, to the input embedding~\cite{RayDiffusion,LVSM}.
Both approaches supply positional information as feature values; neither imposes the relative transformation law in \cref{app:eq:group_interactions}.
The network must learn how these coordinates should modify feature comparison and aggregation.
RigidPE supplies this operation through explicit relative rigid transformations.

\paragraph{2D RoPE and mixed RoPE.}
Axial 2D RoPE~\cite{RoPE,RoPEViT} assigns position $a_i=(u_i,v_i)^\top$ and splits channels between rotations driven by $u_i$ and $v_i$.
Mixed RoPE replaces axis-aligned frequencies with learned vectors $\omega_r\in\mathbb R^2$, giving $\rho(a_i)=\bigoplus_r\operatorname{Rot}(\omega_r^\top a_i)$.
Both encode image-coordinate differences through QK rotations.
These differences describe the image sampling grid but do not specify relative camera orientation or translation.
RigidPE derives token orientations from intrinsics and patch centers, then places these frames using camera poses, so within-view and cross-view interactions share one geometric definition.

\paragraph{STRING.}
STRING~\cite{STRING} encodes a coordinate vector $a\in\mathbb R^m$ with learned, commuting, skew-symmetric generators:
\begin{equation}
\label{app:eq:string}
\begin{aligned}
\rho(a)&=\exp\!\left(\sum_{r=1}^m a_rL_r\right),\\
L_r^\top&=-L_r,\qquad [L_r,L_s]=0.
\end{aligned}
\end{equation}
Commutativity ensures $\rho(a_i)^\top\rho(a_j)=\rho(a_j-a_i)$.
Up to an orthogonal change of basis, these operators consist of rotary blocks with learned frequency vectors.
This enriches the encoding of coordinate differences while retaining an additive positional group.
Rigid motions compose through $(R,t)(R',t')=(RR',t+Rt')$; this rotation--translation coupling is built into RigidPE's positions and representations.

\paragraph{CaPE and GTA.}
CaPE~\cite{CaPE} offers two camera encodings.
Its 4-DoF version applies rotary blocks to azimuth, elevation, roll, and log radius, thereby encoding angle differences and radius ratios.
Its 6-DoF version uses repeated homogeneous camera matrices, producing QK interactions with $T_{c(i)}^{-1}T_{c(j)}$ under our convention.
GTA~\cite{GTA} extends relative feature transformation to VO-PE and combines homogeneous camera blocks, Wigner-$D$ rotation blocks, and rotary image-coordinate blocks through a direct sum.
In both 6-DoF CaPE and GTA, the rigid-motion component is restricted to the homogeneous representation.
GTA's additional Wigner-$D$ components enrich rotation encoding but have no translation action.
All patches in one image share its camera and Wigner-$D$ blocks; patch locations enter through the separate image-coordinate blocks.
RigidPE assigns each patch an $\mathrm{SE}(3)$ pose and encodes it throughout the feature space using general representations, including blocks that couple higher rotation orders to translation.

\paragraph{PRoPE.}
PRoPE~\cite{PRoPE} incorporates camera intrinsics into the matrix blocks and retains 2D RoPE for patch locations, allocating half of each head to each component.
Let $\bar K_c=\operatorname{diag}(K_c,1)$.
In our camera-to-world convention, define
\begin{equation}
\label{app:eq:prope_affine}
\begin{aligned}
F_c&=T_c\bar K_c^{-1},\\
F_{c(i)}^{-1}F_{c(j)}
&=\bar K_{c(i)}T_{c(i)}^{-1}T_{c(j)}\bar K_{c(j)}^{-1}.
\end{aligned}
\end{equation}
The second line is PRoPE's relative projective matrix, used in both QK-PE and VO-PE.
We can interpret $F_c$ as an element of the ambient affine group $\operatorname{Aff}(3)$, acting through its natural matrix representation.
The physically parameterized camera matrices need not themselves form a subgroup.
The geometric feature action remains repeated copies of this four-dimensional homogeneous operator, without extending to a general representation family.
Within one view, this matrix contribution is the identity, leaving 2D RoPE to distinguish patches.
RigidPE incorporates intrinsics into each token's $\mathrm{SE}(3)$ pose and uses general group representations, allowing every block to encode both within-view and cross-view geometry.

\paragraph{DPPE.}
DPPE~\cite{DPPE} revises the matrix component of PRoPE while retaining its image-coordinate RoPE.
The additive variant partitions features into a component transformed by intrinsics and camera rotation and a component receiving repeated translation vectors additively.
The dual variant replaces the projection operator with its inverse transpose.
Using $F_c$ from \cref{app:eq:prope_affine}, its relative operator is
\begin{equation}
\label{app:eq:dppe_dual}
\bigl(F_{c(i)}^{-1}F_{c(j)}\bigr)^{-\top}
=F_{c(i)}^\top F_{c(j)}^{-\top}.
\end{equation}
This moves the translation contribution into the final coordinate of each four-dimensional block.
The dual construction is related to the plane representation in \cref{app:eq:exterior_representations}, while the additive variant uses a different feature-injection mechanism.
These designs alter the camera-level action; RigidPE additionally changes the position assigned to each token and generalizes the representation beyond homogeneous and dual-homogeneous blocks.

\paragraph{RoRE.}
RoRE~\cite{RoRE} assigns a ray-coordinate vector to each patch and converts it into rotary phases using learned frequencies.
Its asymmetric extension augments the ray coordinates with shifted negative copies, schematically $\zeta_i=(\ell_i,-\ell_i+b)$, before computing phases $\theta_i=W\zeta_i$.
The resulting QK rotations encode differences of these phase vectors.
This accommodates different camera models through their rays, but still defines token positions as coordinate vectors with an additive difference law.
It does not assign a rigid frame to each token or represent the composition of relative rigid motions.
The coordinate differences and learned frequency directions also depend on the chosen world frame.
A common rigid transformation of the rays does not generally leave these phases unchanged.
RigidPE defines token positions in $\mathrm{SE}(3)$ and represents the relative frame $g_i^{-1}g_j$, whose invariance follows from the group law.

\paragraph{SCoPE.}
SCoPE~\cite{SCoPE} adds learned ray embeddings to queries and keys.
Its basic construction uses the Pl\"ucker components in opposite orders:
\begin{equation}
\label{app:eq:scope_injection}
\hat q_i=\tilde q_i+E_q(w_i,m_i),\qquad
\hat k_i=\tilde k_i+E_k(m_i,w_i),
\end{equation}
where $\tilde q_i,\tilde k_i$ retain the backbone's RoPE and $E_q,E_k$ are learned projections.
The positional pairing can recover the reciprocal product $w_i^\top m_j+m_i^\top w_j$ under an appropriate choice of projections.
Its practical Normalize-Gate-Inject scheme replaces the raw moment by its direction and log magnitude, then normalizes and gates the projected features.
This supplies additive geometric terms to QK scores, with no corresponding relative transformation of values.
It does not enforce the representation law on learned features.
RigidPE explicitly transforms features according to their relative rigid frames in both QK-PE and VO-PE.
Our NVS baseline uses SCoPE's ray-injection component without the video backbone's RoPE.

\paragraph{RayRoPE.}
RayRoPE~\cite{RayRoPE} predicts a depth for each token at each attention layer, forming a ray segment from its camera center to a point along the ray.
For each query camera, it transforms the ray origin into that camera frame and projects the endpoint to obtain image coordinates and inverse depth.
RoPE encodes this six-dimensional description in QK-PE and VO-PE.
An additional predicted uncertainty defines an interval over projected positions, whose expected rotary encoding attenuates uncertain frequencies.
Its implementation uses rays through three patch corners to capture patch orientation.
Depth and projection enrich the coordinate description, but its rotary encoding still acts on coordinate differences, without defining token positions as $\mathrm{SE}(3)$ poses.
The resulting key/value encoding depends on the query camera and must be recomputed across query views.
RigidPE assigns an $\mathrm{SE}(3)$ pose using each patch-center ray and encodes it through general rigid-motion representations once per token, without depth prediction or query-dependent projection.

\paragraph{URoPE.}
URoPE~\cite{URoPE} uses fixed depth anchors assigned to attention heads.
For head $h$, a key patch in camera $c(j)$ is lifted and projected into query camera $c$:
\begin{equation}
\label{app:eq:urope_projection}
\begin{aligned}
X_j^h&=t_{c(j)}+\delta_hR_{c(j)}K_{c(j)}^{-1}p_j,\\
a_{j\to c}^h&=\pi\!\left(K_cR_c^\top(X_j^h-t_c)\right),
\end{aligned}
\end{equation}
where $\delta_h$ is an anchor depth and $\pi(x,y,z)=(x/z,y/z)^\top$.
It applies 2D RoPE to the query position $a_i$ and projected key position $a_{j\to c}^h$.
Our NVS adaptation also rotates values and applies the inverse query rotation to the output.
Same-view interactions reduce to ordinary 2D RoPE; cross-view interactions sample positions along epipolar lines.
Although depth anchors incorporate 3D geometry, the encoded positions remain 2D coordinates in the query image plane.
As in RayRoPE, the encoded key depends on the query view.
Its multi-view implementation separates queries by view and repeats keys and values accordingly.
RigidPE defines each token's position as a query-independent $\mathrm{SE}(3)$ pose and encodes relative rigid motions through general group representations, avoiding view-dependent replication and projection.

\paragraph{UCPE: relative ray encoding.}
UCPE's relative ray encoding~\cite{UCPE} also assigns a rigid frame to each ray, with its origin at the camera center and its $z$-axis along the ray.
It fixes the remaining orientation using the camera's downward axis.
Expressed in camera coordinates with $e_y=(0,1,0)^\top$, its construction is
\begin{equation}
\label{app:eq:ucpe_frame}
\begin{aligned}
x_i^\downarrow&=\frac{e_y\times d_i}{\|e_y\times d_i\|},
\qquad y_i^\downarrow=d_i\times x_i^\downarrow,\\
Q_i^\downarrow&=\begin{pmatrix}x_i^\downarrow&y_i^\downarrow&d_i\end{pmatrix},\\
T_i^\downarrow&=
\begin{pmatrix}R_cQ_i^\downarrow&t_c\\0&1\end{pmatrix}.
\end{aligned}
\end{equation}
Thus, the local $y$-axis follows the projection of camera down onto the plane perpendicular to the ray.
UCPE repeats the homogeneous ray transform over half of the feature channels and applies 2D RoPE to the other half, using the combined operator in QK-PE and VO-PE.

The differences from RigidPE are threefold.
First, UCPE fixes ray-frame roll with a downward reference; RigidPE selects the minimum-angle rotation from the camera frame in \cref{eq:minimal_rotation}.
Second, UCPE uses only the homogeneous rigid-motion representation; RigidPE supports the general representation family and its higher-order blocks.
Third, UCPE combines ray transforms with image-coordinate RoPE; RigidPE mainly encodes the token's rigid pose through all channels, using the same geometry within and across views.

%% file: sec/D_more_experimental_results.tex
\section{More Experimental Results}
\label{app:sec:more_experimental_results}

We supplement the main experiments with additional NVS comparisons in \cref{app:sec:additional_nvs}, feature analysis in \cref{app:sec:feature_organization}, numerical diagnostics in \cref{app:sec:numerical_stability}, and qualitative results in \cref{app:sec:qualitative_results}.

\subsection{Additional Novel-View Synthesis Results}
\label{app:sec:additional_nvs}

\paragraph{Comparison with UCPE.}
We further compare RigidPE with the relative ray encoding of UCPE~\cite{UCPE} using the decoder-only setup in \cref{sec:nvs}.
The comparison retains the same reconstruction backbone and training configuration on DL3DV and RealEstate10K.
As discussed in \cref{app:sec:existing_encodings}, both methods assign a rigid frame to each patch, but differ in frame construction and representation.
UCPE uses a downward reference, homogeneous transformations, and additional 2D RoPE; RigidPE uses minimum-angle frames and general $\mathrm{SE}(3)$ representations across all channels.
\cref{app:tab:ucpe} shows that RigidPE improves all reconstruction metrics on both datasets, with comparable computational cost.
This supports the benefit of our formulation beyond using homogeneous ray frames alone.

\begin{table}[t]
\centering
\caption{Comparison with UCPE's relative ray encoding.}
\label{app:tab:ucpe}
\small
\setlength{\tabcolsep}{3pt}
\begin{tabular}{llccc}
\toprule
Dataset & Method & PSNR $\uparrow$ & SSIM $\uparrow$ & LPIPS $\downarrow$ \\
\midrule
\multirow{2}{*}{DL3DV} & UCPE & \underline{25.25} & \underline{0.7892} & \underline{0.1861} \\
 & RigidPE & \textbf{25.40} & \textbf{0.7948} & \textbf{0.1794} \\

\midrule
\multirow{2}{*}{RE10K} & UCPE & \underline{33.19} & \underline{0.9477} & \underline{0.0717} \\
 & RigidPE & \textbf{33.36} & \textbf{0.9496} & \textbf{0.0694} \\
\bottomrule
\end{tabular}
\vspace{3pt}

\begin{tabular}{lcc}
\toprule
Method & Step time (s) $\downarrow$ & Memory (GiB) $\downarrow$ \\
\midrule
UCPE & \underline{2.73} & \textbf{85.5} \\
RigidPE & \textbf{2.51} & \underline{90.7} \\
\bottomrule
\end{tabular}
\end{table}

\begin{figure}[t]
    \centering
    \includegraphics[width=0.9\linewidth]{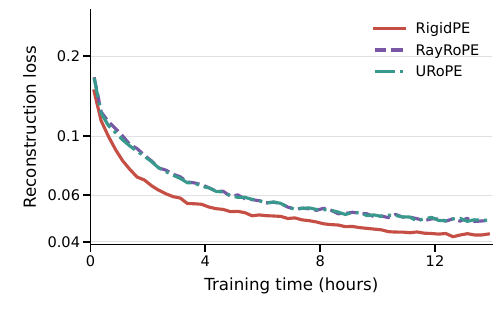}
    \caption{\textbf{Reconstruction loss versus training time.}
    RigidPE reaches lower loss than RayRoPE and URoPE within the same training time.}
    \label{app:fig:training_time}
\end{figure}

\paragraph{Training budget.}
We train all six decoder-only methods for 20k steps on DL3DV with the same batch size, learning-rate schedule, and reconstruction loss.
In \cref{app:tab:20k}, RigidPE outperforms Pl\"ucker, PRoPE, and SCoPE, while RayRoPE and URoPE achieve better reconstruction at this step budget.
Their query-view projections and multi-frequency rotary encodings provide useful geometric biases for learning from a fixed number of updates.
These operations also make each update more expensive.
We therefore compare reconstruction loss against training time in \cref{app:fig:training_time}, using the common time interval of the three runs.
The curves average $\mathcal L_{\rm rec}$ from \cref{app:eq:nvs_loss} in 15-minute intervals.
RigidPE reaches lower loss within the same training time, demonstrating a favorable trade-off between reconstruction quality and training cost.

\begin{table}[t]
\centering
\caption{DL3DV decoder-only results after 20k training steps.}
\label{app:tab:20k}
\small
\setlength{\tabcolsep}{6pt}
\begin{tabular}{lccc}
\toprule
Method & PSNR $\uparrow$ & SSIM $\uparrow$ & LPIPS $\downarrow$ \\
\midrule
Pl\"ucker & 24.02 & 0.7413 & 0.2192 \\
PRoPE & 24.27 & 0.7459 & 0.2244 \\
RayRoPE & \textbf{24.97} & \textbf{0.7753} & \textbf{0.1964} \\
URoPE & \underline{24.90} & \underline{0.7742} & \underline{0.1966} \\
SCoPE & 24.28 & 0.7521 & 0.2159 \\
RigidPE & 24.64 & 0.7658 & 0.2037 \\
\bottomrule
\end{tabular}
\end{table}

\paragraph{Camera estimation during joint training.}
\cref{app:tab:joint_camera} reports the camera estimates from the decoder-only NVS experiments.
All methods use the camera-estimator architecture in \cref{app:sec:camera_estimator}, with the same camera supervision and gradients from reconstruction.
Here positional encodings are varied in the reconstruction network; the camera estimator retains its learned image positional embeddings.
This experiment complements the standalone camera-estimation task, where RigidPE is applied inside the estimator's local attention.
The metrics follow \cref{app:eq:camera_metrics,app:eq:camera_ate}.
RigidPE yields competitive camera estimates on both datasets, with particularly strong translation and trajectory accuracy.
Its reconstruction gains thus coexist with accurate camera prediction under joint optimization.

\begin{table*}[t]
\centering
\caption{Camera estimation from jointly trained decoder-only NVS models.
All metrics are lower-is-better.}
\label{app:tab:joint_camera}
\small
\setlength{\tabcolsep}{4pt}
\begin{tabular}{lccccc|ccccc}
\toprule
\multirow{2}{*}{Method}
& \multicolumn{5}{c|}{DL3DV} & \multicolumn{5}{c}{RealEstate10K} \\
\cmidrule(lr){2-6}\cmidrule(lr){7-11}
& RRE & RTEA & RTE & ATE & LFE & RRE & RTEA & RTE & ATE & LFE \\
\midrule
Pl\"ucker & 1.413 & 2.612 & 0.0419 & 0.0241 & \underline{0.0223} & 0.6867 & 5.412 & 0.0727 & 0.0212 & \textbf{0.0486} \\
PRoPE & \textbf{1.304} & \textbf{2.474} & \underline{0.0403} & \underline{0.0234} & 0.0344 & 0.6130 & \underline{5.343} & \underline{0.0721} & \underline{0.0202} & \underline{0.0493} \\
RayRoPE & 1.391 & 3.032 & 0.0486 & 0.0248 & \textbf{0.0216} & \textbf{0.5782} & 5.406 & 0.0735 & 0.0212 & \underline{0.0493} \\
URoPE & 1.969 & 3.131 & 0.0538 & 0.0326 & 0.0334 & 1.0879 & 5.881 & 0.0802 & 0.0242 & 0.0803 \\
SCoPE & 1.388 & 2.878 & 0.0459 & 0.0255 & 0.0268 & 1.2327 & 5.445 & 0.0745 & 0.0225 & 0.0946 \\
RigidPE & \underline{1.371} & \underline{2.486} & \textbf{0.0400} & \textbf{0.0220} & 0.0272 & \underline{0.5899} & \textbf{5.228} & \textbf{0.0703} & \textbf{0.0201} & 0.0530 \\
\bottomrule
\end{tabular}
\end{table*}

\subsection{Content Learning and Geometric Encoding}
\label{app:sec:feature_organization}

\paragraph{Setup and measure.}
We extend the feature analysis in \cref{sec:ablations_analysis} to additional decoder layers and scenes.
The quantitative analysis uses four DL3DV scenes, layers 1, 6, 12, 18, and 24, and head 0.
For each scene, we retain the same 192 patch tokens from each of eight source views across methods and encoding states.
We analyze Q and K after QK normalization and before positional encoding, together with V and their encoded counterparts.
For features $f_i$ with view labels $v_i$, view purity is
\begin{equation}
\label{app:eq:view_purity}
P_k=\frac{1}{Nk}\sum_{i=1}^{N}
\sum_{j\in\mathcal N_k(i)}\mathbf 1[v_i=v_j],
\end{equation}
where $\mathcal N_k(i)$ contains the $k$ nearest neighbors of $f_i$ in the original 64-dimensional feature space, excluding itself.
We use Euclidean distance and $k=30$ unless specified otherwise.
Q/K/V are measured separately before averaging across scenes.

\begin{figure*}[t]
    \centering
    \includegraphics[width=\textwidth]{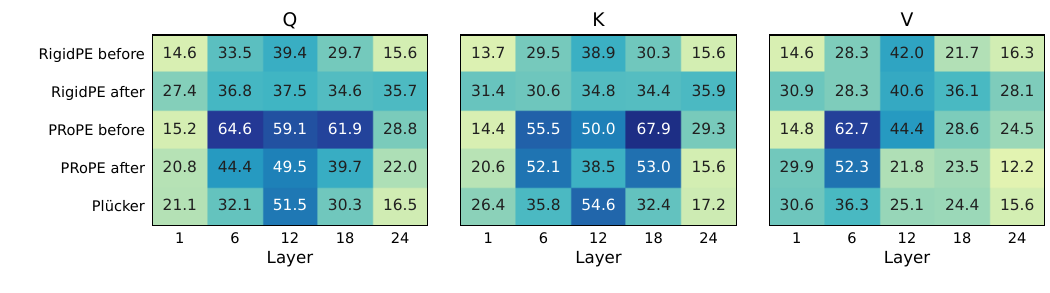}
    \caption{\textbf{View purity across decoder layers.}
    RigidPE shows less view organization before encoding and stronger increases from explicit transformation, with changes that vary across layers.
    Values are percentages averaged over four scenes.}
    \label{app:fig:view_purity}
\end{figure*}

\paragraph{Organization across layers.}
\cref{app:fig:view_purity} shows that RigidPE's pre-encoding features are generally less organized by view than those of PRoPE, while its explicit transformations increase view purity most clearly in the first and final layers.
The change varies with depth, including a decrease at layer 12.
PRoPE already has strong view structure before encoding in intermediate layers, and its purity decreases after encoding in the later sampled layers.
Pl\"ucker has no Q/K/V positional transform and therefore has only one feature state.
These results support a functional distinction: RigidPE relies more on explicit geometric transformations to organize features by view, reducing the need for content features to carry that organization themselves.

\paragraph{Sensitivity to the measure.}
\cref{app:tab:view_robustness} averages Q/K/V and the five layers within each scene, then averages the four scene values.
Changing the neighborhood size or using cosine distance preserves the overall pattern: RigidPE increases view purity through encoding, whereas PRoPE has stronger pre-encoding organization.
The cosine-distance results show that the observed change is not explained solely by feature magnitudes.

\begin{table}[t]
\centering
\caption{View purity (\%) under different neighborhood definitions, averaged across scenes, layers, and Q/K/V.
Higher values indicate stronger view organization.}
\label{app:tab:view_robustness}
\small
\setlength{\tabcolsep}{2.2pt}
\begin{tabular}{llcccc}
\toprule
\multirow{2}{*}{Method} & \multirow{2}{*}{State}
& \multicolumn{3}{c}{Euclidean} & Cosine \\
\cmidrule(lr){3-5}\cmidrule(lr){6-6}
& & $k=10$ & $k=30$ & $k=60$ & $k=30$ \\
\midrule
RigidPE & Before & 30.3 & 25.6 & 22.8 & 25.7 \\
RigidPE & After & 42.2 & 33.5 & 28.4 & 33.9 \\
\midrule
PRoPE & Before & 50.9 & 41.4 & 35.3 & 41.6 \\
PRoPE & After & 40.4 & 33.1 & 28.8 & 33.3 \\
\midrule
Pl\"ucker & -- & 37.8 & 30.0 & 25.6 & 30.3 \\
\bottomrule
\end{tabular}
\end{table}

\begin{figure*}[t]
    \centering
    \includegraphics[width=\textwidth]{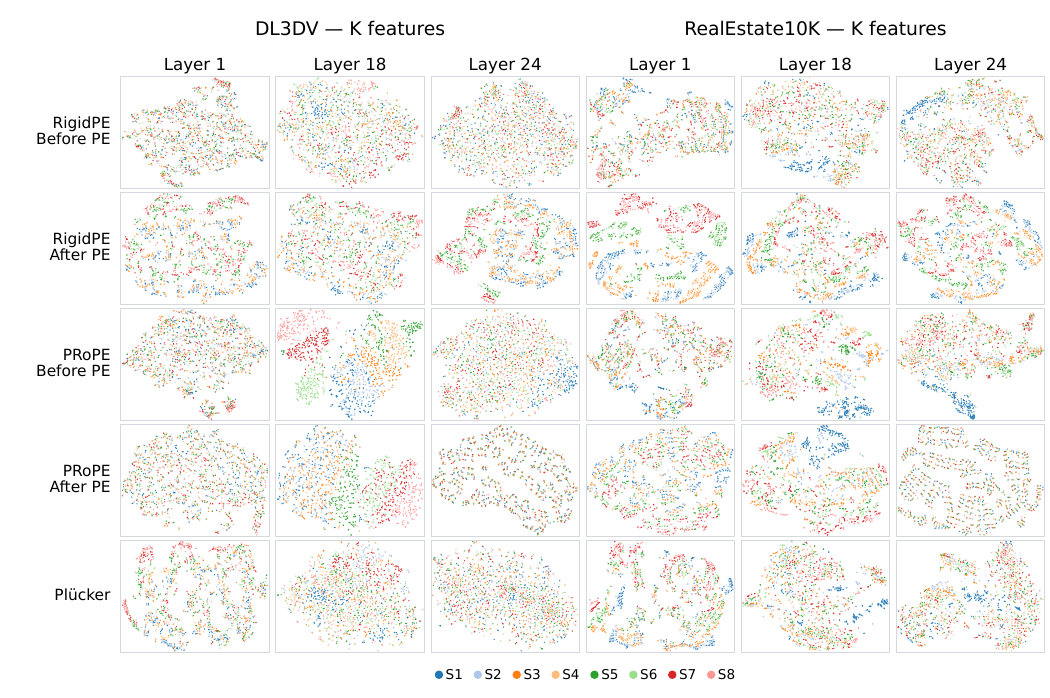}
    \caption{\textbf{View structure in key features.}
    Across two scenes, RigidPE's group transformations turn mixed features into clearer view-specific groups.
    Colors identify the eight source views.}
    \label{app:fig:tsne_keys}
\end{figure*}

\begin{figure}[t]
    \centering
    \includegraphics[width=\linewidth]{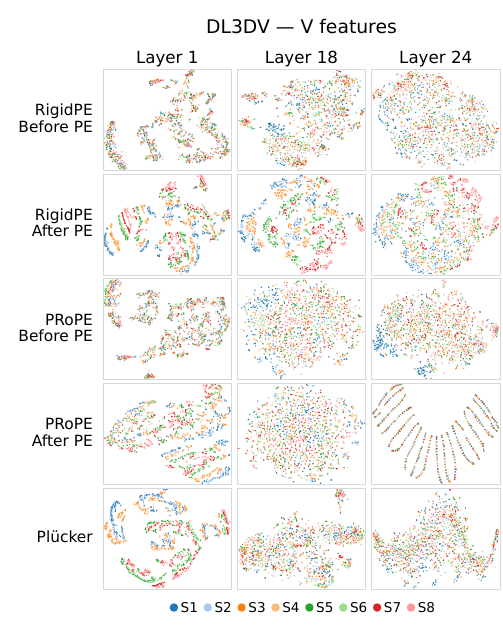}
    \caption{\textbf{View structure in value features.}
    Explicit transformations also organize the V features used for aggregation.
    Colors identify source views in a DL3DV scene.}
    \label{app:fig:tsne_values}
\end{figure}

\paragraph{Feature visualizations.}
\cref{app:fig:tsne_keys} shows K features from selected DL3DV and RealEstate10K scenes, and \cref{app:fig:tsne_values} shows the V branch.
Within each scene, panels use identical sampled tokens, colored by source view; t-SNE~\cite{tSNE} is fitted separately for each method, layer, and state.
RigidPE's initially mixed features develop clearer view-specific groups after encoding, especially in the first and final layers.
The V examples show that this geometric organization also affects the features used in aggregation.
Together with the measurements in the original feature space, these visualizations support the separation between content learning and geometric encoding observed in the main text.

\subsection{Numerical Stability}
\label{app:sec:numerical_stability}

\begin{figure*}[t]
    \centering
    \includegraphics[width=\textwidth]{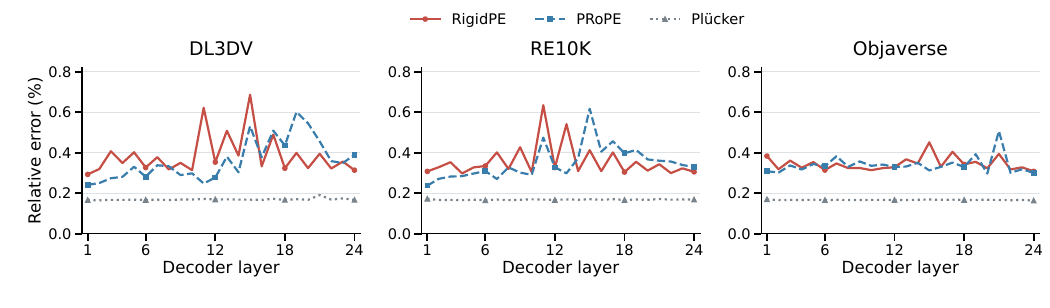}
    \caption{\textbf{Attention accuracy across datasets.}
    RigidPE maintains small local BF16 errors relative to FP64 throughout the decoder, comparable in magnitude to PRoPE.}
    \label{app:fig:attention_accuracy}
\end{figure*}

\paragraph{Attention accuracy.}
We evaluate RigidPE, PRoPE, and Pl\"ucker on the same 128 scenes per dataset from DL3DV, RealEstate10K, and Objaverse, with eight source and four target views.
DL3DV and RealEstate10K use each model's predicted cameras; Objaverse uses the ground-truth cameras with the training-time scale normalization.
At each of the 24 decoder layers, we retain 48 query tokens, all 12 heads, and the complete key/value sequence.
Starting from identical pre-encoding Q/K/V within each model, we compare BF16 computation with an FP64 reference that independently reconstructs the positional transforms.
Let $Y_\ell$ stack the sampled attention outputs after output positional encoding and before the learned output projection.
The layer-wise relative error is
\begin{equation}
\label{app:eq:attention_error}
\epsilon_\ell=
\frac{\|Y_\ell^{\rm BF16}-Y_\ell^{\rm FP64}\|_F}
     {\|Y_\ell^{\rm FP64}\|_F}.
\end{equation}
This measures local numerical error at each layer using matched inputs.
\cref{app:fig:attention_accuracy} shows small errors on all three datasets, with RigidPE and PRoPE in the same range and no sustained growth toward later layers.
The results support the numerical reliability of the non-orthogonal transformations used by RigidPE.

\begin{figure*}[t]
    \centering
    \includegraphics[width=\textwidth]{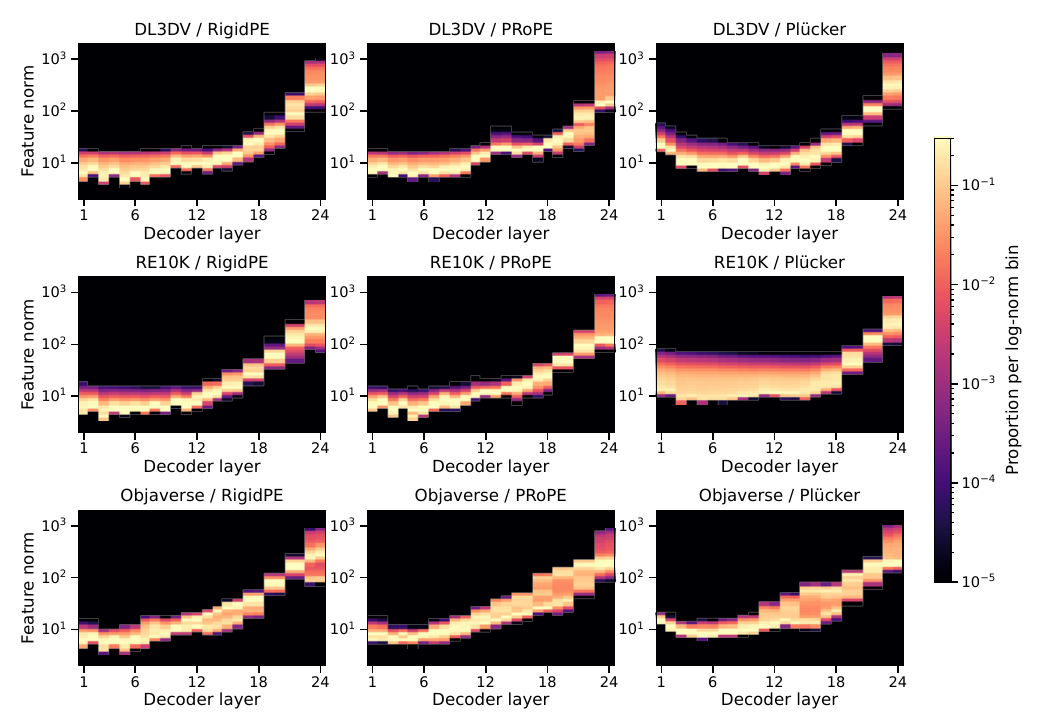}
    \caption{\textbf{Feature-norm distributions across layers.}
    Late-layer norm growth occurs with all three encodings; RigidPE exhibits no exceptional high-norm tail.
    Each column of a heatmap is normalized to unit probability.}
    \label{app:fig:feature_norms}
\end{figure*}

\paragraph{Feature magnitudes.}
We measure patch-feature norms at each block output, before the next normalization, combining source and target patches.
\cref{app:fig:feature_norms} shows the distribution at every layer using shared logarithmic bins.
All three methods exhibit larger norms near the output, while RigidPE has no unusually large tail relative to the baselines.
No nonfinite values occur in the recorded norms or predictions.
Combined with the direct error measurements, this indicates that the observed norm growth does not cause severe numerical distortion in these models.

\paragraph{Translation degree and scale.}
To isolate translation sensitivity, we use 8,192 shared 64-dimensional random features and isotropic translation directions, with rotation fixed to the identity.
We compare the default RigidPE representation and homogeneous blocks with representations containing quadratic and cubic translation terms.
Define $\Sigma_p(T)=\operatorname{Sym}^p(T)$ in an orthonormal symmetric-tensor basis.
For a four-dimensional homogeneous matrix, $\Sigma_p$ has dimension $\binom{p+3}{3}$ and translation degree at most $p$.
The comparison layouts are
\begin{equation}
\label{app:eq:stress_layouts}
\begin{aligned}
\rho_{\rm hom}(T)&=\Sigma_1(T)^{\oplus16},\\
\rho_{\rm quad}(T)&=\Sigma_2(T)^{\oplus4}\oplus\Sigma_1(T)^{\oplus6},\\
\rho_{\rm cubic}(T)&=\Sigma_3(T)\oplus\Sigma_2(T)^{\oplus2}
                    \oplus\Sigma_1(T)^{\oplus6}.
\end{aligned}
\end{equation}
All layouts occupy 64 channels.
The default RigidPE representation contains higher rotation orders but remains linear in translation.
We vary $s=\|t\|_2$ from $1/16$ to $64$, with a zero-translation control.
Normalized Gaussian features are quantized once to BF16 so both precision settings use identical inputs; matrices are constructed in FP32 and cast to the tested precision.

For $A=\rho(T)$, we apply $A$ followed by $A^{-1}$, and also test the inverse-transpose/transpose pair used by queries.
The recovery error is
\begin{equation}
\label{app:eq:recovery_error}
E_{\rm rec}=
\left(\frac{\sum_n\|\widehat x_n-x_n\|_2^2}
{\sum_n\|x_n\|_2^2}\right)^{1/2},
\end{equation}
where $\widehat x_n$ is the recovered feature after both finite-precision operations.
Inverse operators are constructed from the group inverse.

\begin{figure*}[t]
    \centering
    \includegraphics[width=\textwidth]{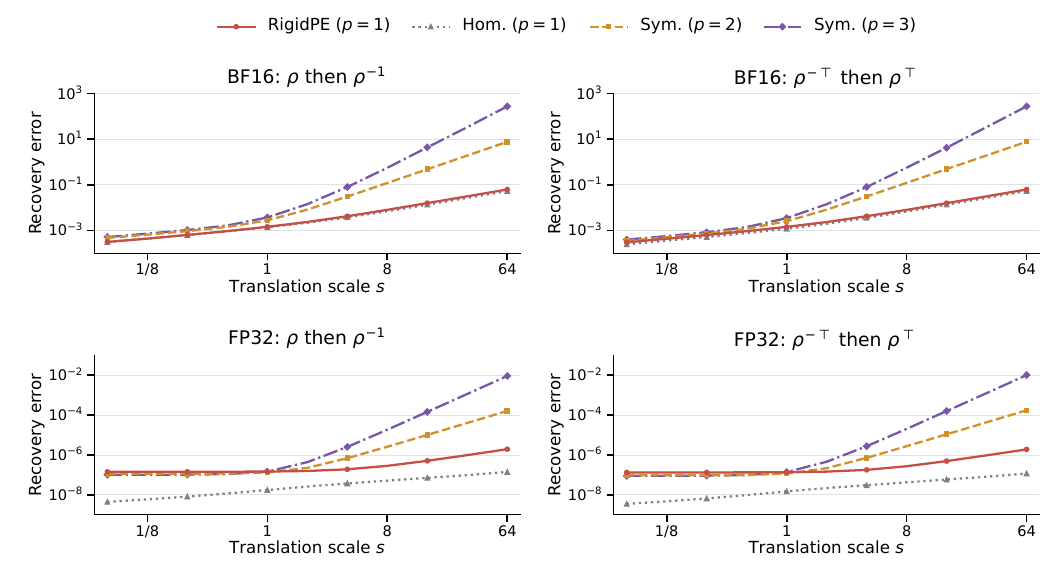}
    \caption{\textbf{Translation sensitivity across precisions and transformation paths.}
    Higher-degree translation terms produce faster recovery-error growth with scale in both BF16 and FP32.
    Here $p$ is the maximum translation degree.}
    \label{app:fig:translation_stress}
\end{figure*}

\cref{app:fig:translation_stress} shows that quadratic and cubic translation terms produce much faster error growth with scale in both precision settings and both transformation paths.
Higher precision reduces absolute errors but preserves this sensitivity to translation degree.
High-degree terms amplify intermediate components, and the inverse transformation can magnify their rounding errors through cancellation.
This agrees with the condition-number relation
\begin{equation}
\label{app:eq:symmetric_condition}
\kappa_2\!\left(\operatorname{Sym}^p(T)\right)=\kappa_2(T)^p
\end{equation}
in the orthonormal basis: pure symmetric powers of the extremal singular vectors attain the largest and smallest singular values raised to $p$.
The stress range extends beyond the observed normalized camera-center magnitudes, whose maxima are below 1.7 in the three RigidPE evaluations.
It exposes potential precision loss at larger scales and motivates at-most-linear translation dependence, while the real-model measurements establish reliability at the scales used in our experiments.

\subsection{Additional Qualitative Results}
\label{app:sec:qualitative_results}

\begin{figure*}[t]
    \centering
    \includegraphics[width=\textwidth]{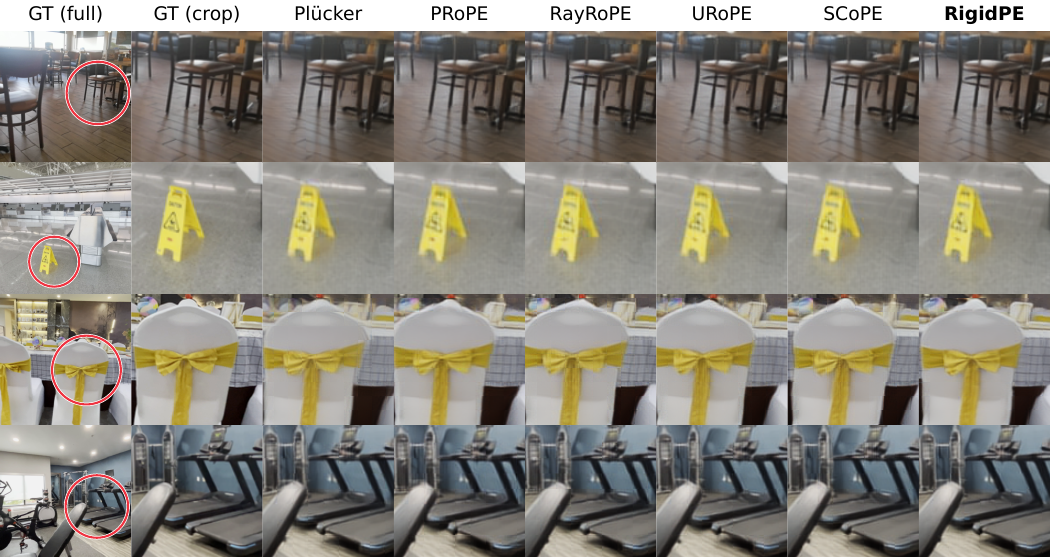}
    \caption{\textbf{Additional qualitative comparisons on DL3DV.}
    RigidPE preserves clearer object boundaries and fine structures.
    Circles mark the regions enlarged across all methods.}
    \label{app:fig:nvs_dl3dv}
\end{figure*}

\begin{figure*}[t]
    \centering
    \includegraphics[width=\textwidth]{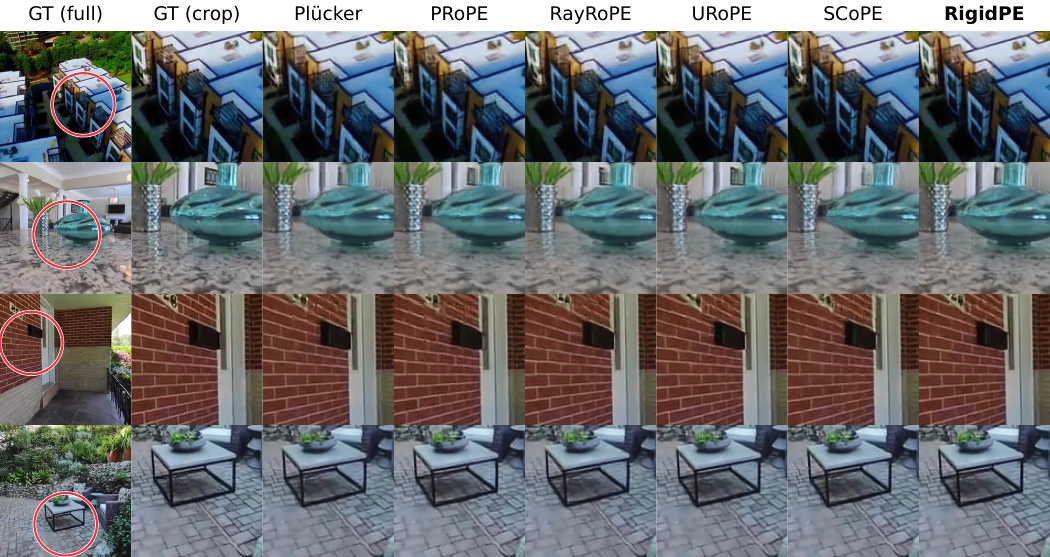}
    \caption{\textbf{Additional qualitative comparisons on RealEstate10K.}
    RigidPE better preserves facade details, repeated patterns, and surface textures.
    Circles mark the regions enlarged across all methods.}
    \label{app:fig:nvs_re10k}
\end{figure*}

\cref{app:fig:nvs_dl3dv,app:fig:nvs_re10k} compare the six decoder-only methods on additional DL3DV and RealEstate10K targets.
All methods receive the same source and target views, and each row shows the same enlarged region across methods.
RigidPE uses the variant with local camera-ray inputs.
The selected examples highlight chair legs and equipment boundaries, building facades, brick patterns, and fine surface textures.
RigidPE preserves sharper structures and more coherent details, providing further visual support for its reconstruction gains across different scene types.

%% file: sec/E_limitations.tex
\section{Limitations}
\label{app:sec:limitations}Our work has several limitations:

\begin{itemize}
    \item \textbf{Limited exploration of representation configurations.}
    We have not systematically explored the choices of $\rho$ and $\rho_V$, representation orders, or channel allocations. Our low-order and higher-order configurations were selected empirically; searching the large configuration space remains computationally expensive.

    \item \textbf{Trade-offs of non-orthogonal representations.}
    Our non-orthogonal representations do not retain the same straightforward multi-frequency encoding mechanism for translations as conventional RoPE, and may introduce additional numerical stability concerns. These limitations reflect an inherent trade-off when constructing finite-dimensional representations that faithfully capture the non-compact structure of the translational component of $\mathrm{SE}(3)$.


    \item \textbf{Limited evaluation on generative models.}
    Our experiments focus on discriminative and reconstruction tasks; applicability to generative architectures such as Diffusion Transformers (DiT) remains untested.

    \item \textbf{Limited evaluation of temporal dynamics.}
    We primarily study static spatial scenes and have not evaluated RigidPE on scenes or tasks with substantial temporal dynamics.

    \item \textbf{Lack of specialized computational kernels.}
    Although the group transformations involved in our method have sparse matrix structures, our current implementation uses dense matrix operations. Dedicated operators and kernels that exploit this sparsity could potentially reduce computational overhead and improve efficiency.

    \item \textbf{Limited camera model coverage.}
    Our theoretical formulation and most of the experimental settings assume conventional pinhole cameras. We have not yet validated the method under more challenging camera models, including non-central cameras, wide-angle cameras, and cameras with strong lens distortion. Its generalization to these settings remains to be investigated.
\end{itemize}

These limitations mainly stem from computational constraints, which restricted the scope of our representation search and experimental evaluation. We leave these directions and more efficient implementations to future work.